\documentclass{article}
\usepackage{microtype}
\usepackage{graphicx}
\usepackage{booktabs}
\usepackage{amsmath,amssymb,mathtools,amsthm}

\newif\ifdraft\draftfalse
\newif\iflocal\localtrue
\theoremstyle{plain}
\newtheorem{theorem}{Theorem}
\newtheorem{proposition}{Proposition}
\newtheorem{lemma}{Lemma}
\newtheorem{corollary}{Corollary}
\theoremstyle{remark}
\newtheorem{remark}{Remark}
\newtheorem{example}{Example}

\newcommand{\E}{\mathbb{E}}
\newcommand{\Prob}{\mathbb{P}}
\newcommand{\R}{\mathbb{R}}
\newcommand{\KL}{\mathrm{KL}}
\newcommand{\TV}{\mathrm{TV}}
\newcommand{\ES}{\mathrm{ES}}
\newcommand{\CRPS}{\mathrm{CRPS}}
\newcommand{\tD}{\widetilde{D}}

\DeclareRobustCommand{\ctr}{OpenML\nobreakdash-CTR23}
\DeclareRobustCommand{\tpfn}{TabPFN\nobreakdash-3.5}      
\AtBeginDocument{\csname @ifpackageloaded\endcsname{hyperref}{\pdfstringdefDisableCommands{\def\tpfn{TabPFN-3.5}}}{}}
\newcommand{\ticl}{TabICLv2}
\newcommand{\para}[1]{\textit{#1}\enspace}       
\makeatletter
\newcommand{\res}[1]{\@ifundefined{res@#1}{\PackageWarning{paper}{Undefined result #1}\textbf{[#1?]}}{\csname res@#1\endcsname}}
\makeatother
\input{tables/numbers}
\input{tables/check}

\usepackage{preprint}
\newcommand{\bibsty}{plainnat}
\newif\ifanon\anonfalse

\newcommand{\authorname}{Lei Li}
\newcommand{\authoraffil}{LunarAI LLC, Newark, DE, USA}
\newcommand{\authorcontact}{Correspondence to: \href{mailto:lei.li@lunarai.llc}{\texttt{lei.li@lunarai.llc}}}

\runningtitle{Robustness from the Prior}

\hypersetup{pdftitle={Robustness from the Prior: Regression in Context from Contaminated Tables},pdfauthor={\authorname}}

\begin{document}

\twocolumn[
\preprinttitle{Robustness from the Prior:\\ Regression in Context from Contaminated Tables}
\preprintauthor{\authorname}{\authoraffil}{\authorcontact}
]
\preprintnotice{Preprint, December 2026.}


\begin{abstract}
Tabular foundation models predict a new row from the rows of a table that they read as context. They are trained on
synthetic tables without recording errors. We show that when a real table does contain errors, a predictor that is
consistent for the distribution of the rows learns the distribution of the recorded outcomes, errors included. Its excess error then
tends to a constant that is quadratic in the share of bad rows and linear in their size, and more rows do not remove
it. With 4,000 context rows, the excess error of the released \tpfn{} is \res{recmin:4000:TabPFN35}\% to
\res{recmax:4000:TabPFN35}\% above this limit. We then put the errors into the prior: training continues on
synthetic tables whose context rows are contaminated while the query targets stay clean. We prove that the target
of this training weighs the clean and the contaminated reading of a context by their posterior probabilities, and
that it pays on clean tasks only where errors are both hard to detect and consequential. For every filter followed
by any predictor, some weight gives a target at least as good on clean and on contaminated tasks from the prior,
whereas a filter with a fixed cutoff has a cost on clean tables that never vanishes. We chose the recipe on 13 regression tables and tested it on
\res{ho:ntab} others. On these new tables, \res{train:tpfn:minutes} minutes of further training on one GPU cut the
error of \tpfn{} by \res{ho:256:ft/rel:rows_20:gain}\% when a fifth of the context outcomes are off by 8 standard
deviations, at a cost of \res{ho:256:ft/rel:clean:cost}\% on clean tables (at most
\res{ho:256:ft/rel:clean:maxpct}\% on any one), and over fifteen combinations of error
share and size its worst loss against residual filters is \res{ho:reg:256:TabPFN35_ft:worstpct1}\%, against
\res{ho:reg:256:filtmin}\% to \res{ho:reg:256:filtmax}\% for each fixed filter and
\res{ho:reg:256:TabPFN35_gy:worstpct1}\% for an adaptive cutoff. On the first tables the cost on clean
tables falls to \res{r:4000:ft/rel:clean:cost}\% with 4,000 rows. The same
training protects \ticl{} and a diffusion model trained from scratch. For \ticl{} a first recipe cost
\res{ho:256:fc0/rel:clean:cost}\% on the new clean tables; a revised recipe, tested on \res{gr:ntab} further
tables, costs \res{gr:256:fc/rel:clean:cost}\% there and cuts the error under the same errors by
\res{gr:256:fc/rel:rows_20:gain}\%.
\end{abstract}

\ifdraft
\noindent{\small\itshape Draft of 3 December 2026. Passages in italics are notes to the author and disappear with
\texttt{\textbackslash draftfalse} in \texttt{preamble.tex}.}
\fi

\section{Introduction}

TabPFN \citep{hollmann2023,hollmann2025} and TabICL \citep{qu2025,qu2026} predict a new row of a table from its
other rows without fitting any parameters. They are trained once, on millions of synthetic prediction tasks, and at
test time they read the rows of a new table as context. Models of this kind now lead the TabArena benchmark
\citep{erickson2025,jager2026}. The accepted explanation is Bayesian: training on tasks drawn from a prior makes the
network approximate the posterior predictive distribution under that prior \citep{muller2022,nagler2023}.

The priors in use describe clean data, in which every row of the context is a sample from the task at hand. Real
tables are not like that. An outcome is typed with a misplaced decimal point, recorded in the wrong unit, or copied
from the wrong patient.

What does a model with a clean prior do with such a table? If it is consistent, it learns the errors: it
reproduces, with enough rows, the conditional distribution of the rows it is given. When a share
$\varepsilon$ of the outcomes are wrong, that distribution is the contaminated distribution of \citet{huber1964}, a
mixture of the clean distribution and that of the errors. The predictive distribution acquires satellites where the errors are, and its intervals widen
until they cover them. Its regret in continuous ranked probability score on clean outcomes tends to
$\varepsilon^2\int(H-F)^2$, where $F$ and $H$ are the distribution functions of a clean and of an erroneous outcome,
a limit with no free parameter. The released \tpfn{} and \ticl{} approach it from above as the context grows from 64 to 4,000 rows
(Figure~\ref{fig:released}). On synthetic tables the predictive distribution of \tpfn{} converges to the contaminated one; that
of \ticl{} is still on its way at 4,000 rows. More data does not help, because the model does with the data exactly what it was
trained to do.

The usual remedy is to filter the table before predicting. A filter needs a cutoff, and the right cutoff depends on
the size of the errors, which is unknown. A strict cutoff also removes clean rows from the tails, and we show that
the resulting loss on clean tables does not shrink as the table grows.

We study the other remedy, which is to put the errors into the prior. Training tasks are clean with probability
$1-\rho$. Otherwise the context rows pass through an error layer while the query targets stay clean, because the
aim is to predict what a correctly recorded outcome would be. Nothing else changes, and for released models this is
a short continuation of pretraining. The principle has precedents. Noisy examples in training protect transformers
that learn linear regression in context \citep{cheng2024,anwar2025}. Contaminated observations in training give
amortized posterior estimators for cognitive models a bounded influence function \citep{wu2024}. For tabular
foundation models three things were missing: an account of what the released models do under contamination, a
theory of what the modified prior buys and costs, and a comparison at current scale with the filters a practitioner
would use.

On the side of theory, Proposition~\ref{prop:recorded} gives the limit of a predictor with a clean prior.
Proposition~\ref{prop:target} shows that the target of training under contamination weighs the two readings of a
context by their posterior probabilities. Theorem~\ref{thm:price} gives its cost on clean tables as the product of two
factors, how much the model doubts a clean table and how differently it would predict if the table were
contaminated, and Corollary~\ref{cor:price} bounds that cost by $\log\{1/(1-\rho)\}$ and by the error probabilities
of any test of clean against contaminated contexts. By
Theorem~\ref{thm:class}, for every filter followed by any predictor some member of the trained family is at least
as good on clean and on contaminated tasks from the prior at once. By Proposition~\ref{prop:filter}, a filter with a fixed cutoff pays on
clean tables at every context size.

On the side of evidence, we apply the recipe to three architectures. The released weights of \tpfn{} and \ticl{}
are trained further for \res{train:tpfn:minutes} and \res{train:ticl:minutes} minutes on one GPU, and a diffusion
model is trained from scratch with and without errors in its prior. We chose the recipe on the 13 regression tables of
TabArena and tested it on \res{ho:ntab} held out tables of \ctr{}, against criteria fixed in advance. On the new tables, with 256 context rows and a fifth
of the outcomes off by 8 standard deviations, the trained \tpfn{} has \res{ho:256:ft/rel:rows_20} times the error
of the released one, lower
\res{ho:256:ft/rel:rows_20:wintext}, and costs \res{ho:256:ft/rel:clean:cost}\% on clean tables. Against the best of three filters chosen with
knowledge of the errors, the trained model loses at most \res{ho:reg:256:TabPFN35_ft:worstpct1}\% on the new tables
over fifteen combinations of share and size, each fixed
filter loses \res{ho:reg:256:filtmin}\% to \res{ho:reg:256:filtmax}\% in its worst combination, and the adaptive
cutoff of \citet{gervini2002} \res{ho:reg:256:TabPFN35_gy:worstpct1}\%. Errors of unit and of decimal point, unseen in training,
are handled; errors in the covariates, which were in the training prior, are not. For \ticl{} a first recipe failed
on the new clean tables; with its outcome scaling corrected it costs \res{gr:256:fc/rel:clean:cost}\% on
\res{gr:ntab} further held out tables.

Section~\ref{sec:related} places the work in the literature. Section~\ref{sec:theory} sets up tasks and
contamination and states the theory. Section~\ref{sec:method} describes the training recipe and the three models.
Section~\ref{sec:experiments} reports the experiments, and Section~\ref{sec:discussion} discusses what they do and
do not show. The appendix holds the proofs, numerical checks of the theorems, experimental details and further
tables.

\section{Related Work}\label{sec:related}

\para{Tabular foundation models and their priors.} \citet{muller2022} showed that transformers trained on tasks
from a prior approximate the posterior predictive distribution. \citet{nagler2023} and \citet{wakayama2026} give
statistical and generalization theory for this view, and \citet{zhang2025} explain TabPFN in these terms for
statisticians. The prior of TabPFN has changed with each version, from the second \citep{hollmann2025} through
versions 2.5, 3 and 3.5 \citep{grinsztajn2025,grinsztajn2026,jager2026}, and \ticl{} brings a generator of its own
\citep{qu2026}. Desired properties are obtained by changing the prior, adding temporal drift \citep{helli2024} or steering the
generator toward tables on which the model is weak \citep{peroni2025}, and continued pretraining of released weights
does this cheaply \citep{garg2025,kolberg2025}. Closest to our subject, the prior of TabFM \citep{kong2026} randomizes
label noise and missing entries together with the shape of the table. Its report does not say whether the noise
reaches the query targets, and it does not test contaminated contexts.

\para{Contaminated contexts.} Studies of released tabular models under label noise concern classification with
flipped labels, and they conclude that the models are robust \citep{hu2026,qu2026}. For regression with gross
errors we find the opposite, and explain it. For transformers trained on linear regression tasks,
\citet{cheng2024} report that noise in the training prompts improves robustness to noisy demonstrations.
\citet{anwar2025} find that adversarial training protects against prompts built to hijack the prediction.
\citet{cao2026} study heavy tailed noise and \citet{ma2025} shifts of the task distribution, questions that differ
from errors inside the context. \citet{wu2024} add a contamination distribution to the simulator of an amortized
posterior estimator and measure influence functions and breakdown points. Anomaly detection in context
\citep{marszalek2026,wei2026} and learned cleaning \citep{berti2026} address the bad rows themselves.

\para{Robust statistics.} The gross error model is due to \citet{huber1964} and the influence function to
\citet{hampel1974}; \citet{hampel1986} treat both together with the breakdown point. In practice, filters flag rows
or single cells and pass the rest to a standard method, and \citet{rousseeuw2018} and \citet{raymaekers2026}
develop the cellwise case. The Bayesian treatment of outliers has two classical forms. One models the outliers
explicitly as a mixture \citep{box1968}. The other relies on heavy tails, under which the posterior ignores an
observation that conflicts with the rest. \citet{dawid1973} and \citet{ohagan1979} gave conditions for this,
\citet{west1984} applied them to linear regression, and \citet{desgagne2015} extended them to location and scale.
Training under contamination is the first form, amortized.

\para{The gap.} None of the work above describes what a tabular foundation model converges to when its context is
contaminated. None gives the cost and the optimality of a contaminated prior for prediction in context, or compares
such training with filters on real tables with 64 to 4,000 context rows.

\section{Setting and Theory}\label{sec:theory}

\subsection{Tasks, Contamination and the Training Target}

A task is indexed by a parameter $\theta$ with a prior density. Densities are taken with respect to dominating
measures, which for $\theta$ may also count discrete choices such as a causal graph. Given $\theta$, clean rows $(X_i,Y_i)$, with
covariates $X_i\in\R^p$ and outcomes $Y_i\in\R^q$, are independent with a common distribution. Our experiments have $q=1$
except in Section~\ref{sec:multi}. A clean context of size $k$ is $D_k=\{(X_i,Y_i)\}_{i\le k}$, and the query
$(X^*,Y^*)$ is one more independent row. In a contaminated task the predictor sees $\tD_k\sim K_\gamma(\,\cdot\mid D_k)$ in place
of $D_k$. Here $K_\gamma$ is a Markov kernel whose nuisance parameter $\gamma$ has its own prior. The kernel is
arbitrary: errors in outcomes or in covariates, of any size and rate. The query is never contaminated.

Training tasks are clean with probability $1-\rho$ and contaminated with probability $\rho$. Let $C=(\tD_k,X^*)$ be
what the predictor sees, with $\tD_k=D_k$ in a clean task. Write $m_0$ and $m_1$ for the densities of $C$ in clean
and in contaminated tasks, and $q_0(\,\cdot\mid C)$ and $q_1(\,\cdot\mid C)$ for the corresponding conditional distributions
of $Y^*$. The posterior probability that the context is clean is
\[
\pi_0(C)=\frac{(1-\rho)\,m_0(C)}{(1-\rho)\,m_0(C)+\rho\,m_1(C)} .
\]

\begin{proposition}[Training target]\label{prop:target}
Let $S$ be a scoring rule that is strictly proper on a class of distributions containing $q_\rho(\,\cdot\mid C)$
for almost every $C$, and let the expected score of $q_\rho$ be finite. Among predictors with values in that class,
the expected score under the training prior is minimized, uniquely up to null sets, by
\[
q_\rho(\,\cdot\mid C)=\pi_0(C)\,q_0(\,\cdot\mid C)+\{1-\pi_0(C)\}\,q_1(\,\cdot\mid C).
\]
\end{proposition}

The target is a Bayesian model average: it predicts as if the context were clean with weight $\pi_0(C)$, the
posterior probability of a clean context given the context itself, and as if it were contaminated otherwise. The
network computes no posterior, and robustness enters only through $\rho$ and $K_\gamma$. The three training losses used in this paper have this minimizer. They are the logarithmic score on a binned
outcome (\tpfn{}), the pinball loss on a grid of quantiles, whose minimizer is the set of quantiles of $q_\rho$
(\ticl{}), and denoising score matching (the diffusion model; Appendix~\ref{app:sec:price}). A trained network
approximates $q_\rho$. The results below concern $q_\rho$ and its counterpart $q_0$ for a clean prior, as in
\citet{nagler2023}, and Section~\ref{sec:experiments} examines how far the networks follow them.

\subsection{A Clean Prior Learns the Contaminated Distribution}\label{sec:recorded}

Take first a predictor trained on clean tasks only. Suppose that each context row is recorded correctly with
probability $1-\varepsilon$ and otherwise has its outcome replaced by an erroneous value, independently across
rows. Let $q=1$, let $F(t\mid x)=\Prob(Y\le t\mid X=x)$ be the conditional distribution function of a clean outcome and
$H(t\mid x)$ that of an erroneous one. The rows of the context are then independent draws from a distribution with
conditional distribution function
\[
G(t\mid x)=(1-\varepsilon)\,F(t\mid x)+\varepsilon\,H(t\mid x),
\]
the contaminated distribution \citep{huber1964}. Nothing in the rows distinguishes it from a clean distribution with several modes. Under regularity
conditions, a posterior predictive distribution is consistent for the distribution of the rows when it lies in the
support of the prior \citep{schwartz1965}, and otherwise concentrates on the member of the support closest to it in
relative entropy \citep{kleijn2006}. The priors of TabPFN and TabICL mix many generators of structural causal models
\citep{hollmann2025,qu2026}, so we take as hypothesis that the predictive distribution function
$Q_k(\,\cdot\mid x)$ computed from $k$ rows converges to the conditional distribution function of those rows. A
distribution function $Q$ with finite mean is scored at an outcome $y$ by the continuous ranked probability score
$\CRPS(Q,y)=\int\{Q(t)-1(y\le t)\}^2\,dt=\E|W-y|-\tfrac12\E|W-W'|$, with $W$, $W'$ independent draws from $Q$
\citep{gneiting2007}.

\begin{proposition}[A clean prior learns the contaminated distribution]\label{prop:recorded}
Fix $x$, let $F(\cdot\mid x)$ and $H(\cdot\mid x)$ have finite means, and suppose that
$\int\{Q_k(t\mid x)-G(t\mid x)\}^2\,dt\to0$ in probability as $k\to\infty$. Let $Y$ and $Y'$ be independent with distribution
function $F(\cdot\mid x)$ and independent of the context. Then the regret on clean outcomes,
$\E[\CRPS\{Q_k(\cdot\mid x),Y\}-\CRPS\{F(\cdot\mid x),Y\}\mid Q_k]$, converges in probability to
\[
\varepsilon^2\int\{H(t\mid x)-F(t\mid x)\}^2\,dt .
\]
If an erroneous outcome is a clean one moved by $+\delta$ or $-\delta$ with equal probabilities, the limit is
$\varepsilon^2\{\E|Y-Y'+\delta|-\tfrac14\E|Y-Y'+2\delta|-\tfrac34\E|Y-Y'|\}$; if it is always moved by $+\delta$, it
is $\varepsilon^2\{\E|Y-Y'+\delta|-\E|Y-Y'|\}$. When $\delta$ exceeds the range of $F(\cdot\mid x)$ these equal
$\varepsilon^2\{\delta/2-3c(x)/2\}$ and $\varepsilon^2\{\delta-2c(x)\}$, with $c(x)=\tfrac12\E|Y-Y'|$ the expected score of
$F(\cdot\mid x)$ itself, and in the first case, for continuous $F(\cdot\mid x)$, the central interval of $G(\cdot\mid x)$
with nominal level $1-\alpha$ contains a clean outcome with probability $\min\{1,(1-\alpha)/(1-\varepsilon)\}$.
\end{proposition}

The proposition has three consequences. The damage is quadratic in the share of bad rows and linear in their size,
so a few gross errors cost as much as many moderate ones. It does not depend on $k$: more rows bring the predictor
closer to the contaminated distribution, not to the clean one. And it has no constant to fit: given the share and the size of
the errors and the clean score, the limit is a number, which Section~\ref{sec:released} compares with the released
models.

Errors with random signs keep the mean of $F(\cdot\mid x)$ and inflate the variance; intervals of nominal level
$90\%$ then cover clean outcomes almost always once $\varepsilon$ reaches $10\%$. Gross errors in one direction move the median
to the quantile of $F(\cdot\mid x)$ at level $1/\{2(1-\varepsilon)\}$. Appendix~\ref{app:sec:recorded} treats a
parametric clean prior, which fares worse, and the logarithmic score.

\subsection{The Price of Robustness on Clean Tables}

Now let the prior contain the errors. A distribution with a tenth of its mass in two distant satellites then has a small
posterior probability $\pi_0$ of being clean, and the target follows $q_1$, whose aim is the clean outcome. The
question is what this costs when the table is in fact clean. A scoring rule $S$, smaller being better, is proper when
its divergence $d_S(P,Q)=\E\{S(Q,Y)-S(P,Y)\}$, $Y\sim P$, is nonnegative. The price of robustness at context size
$k$ is the expected divergence on clean tasks, $R_k(S)=\E_{m_0}\,d_S(q_0,q_\rho)$, where $\E_{m_0}$ is the
expectation over clean tasks and here and below $q_j$ stands for $q_j(\,\cdot\mid C)$: the excess score of $q_\rho$
over $q_0$ when the context is clean, the premium of \citet{anscombe1960} for protection against errors. For the logarithmic score $d_S$ is the relative entropy. For the energy score
$\ES(Q,y)=\E\|W-y\|-\tfrac12\E\|W-W'\|$, with $W$ and $W'$ independent with distribution $Q$, which for one outcome is
the CRPS, $d_S$ is half the energy distance $\mathcal{D}^2$ \citep{szekely2013,gneiting2007}. Put $a=\rho/(1-\rho)$, and write $\TV$ for total
variation.

\begin{theorem}[Price of robustness]\label{thm:price}
Let $0<\rho<1$, and let $q_0$ and $q_1$ have densities with respect to a common measure and, for the energy score,
finite first moments, for $m_0$ almost every $C$. Then, with $\pi_0=\pi_0(C)$,
\begin{align*}
R_k(\ES)&=\tfrac12\,\E_{m_0}\bigl\{(1-\pi_0)^2\,\mathcal{D}^2(q_0,q_1)\bigr\},\\
R_k(\log)&\le\E_{m_0}\min\bigl\{-\log\pi_0,\,(1-\pi_0)\KL(q_0\,\|\,q_1)\bigr\},
\end{align*}
and $R_k(\log)\ge2\,\E_{m_0}\{(1-\pi_0)^2\,\TV^2(q_0,q_1)\}$.
\end{theorem}

The price is the expected product of two factors: the doubt $\{1-\pi_0(C)\}^2$, the squared posterior
probability that a clean context is contaminated, and a discrepancy between $q_0$ and $q_1$, the change in the
prediction if it were. For the energy score this is an identity, and for the logarithmic score it holds from both
sides, so a price is paid only where contamination is both hard to detect and consequential. Corollary~\ref{cor:price} in Appendix~\ref{app:sec:price} bounds the doubt by how well
clean contexts can be told from contaminated ones. For every $k$ and every kernel,
$R_k(\log)\le\log\{1/(1-\rho)\}$, the bound of a Bayesian mixture with the clean model at prior weight $1-\rho$
\citep[Chapter~9]{cesabianchi2006}, which cannot be improved for errors that look like a different clean task, such as
a systematic shift (Remark~\ref{app:rem:sharp}). And if a test of clean against contaminated contexts has error
probabilities $\alpha_k$ and $\beta_k$, then $R_k(\log)\le2\{2a(\alpha_k+\beta_k)\}^{1/2}$: the price vanishes as fast
as the errors become detectable, exponentially in $k$ for gross errors in a location model
(Example~\ref{app:ex:gross}).

\subsection{Filters}

Consider one outcome whose clean conditional distribution function $F(\cdot\mid x)$ is continuous, with a location
$\mu(x)$ such as the conditional mean. A residual filter with cutoff $b$ keeps a row $(x,y)$ when $|y-\mu(x)|\le b$.
Let $p(x)=\Prob\{|Y-\mu(x)|\le b\mid X=x\}$ be the probability that a clean row at $x$ is kept and
$\widetilde{F}(\cdot\mid x)$ the conditional distribution function of a kept outcome. We grant the filter knowledge of $\mu$, the case
most favorable to it.

\begin{proposition}[A hard filter has a price that does not vanish]\label{prop:filter}
Suppose that the predictor fitted to the kept rows converges at $x$ to $\widetilde{F}(\cdot\mid x)$ and that $p(x)<1$. Then on
clean data, in the limit, every prediction set of nominal level $1-\alpha$ inside the kept range has coverage
$(1-\alpha)\,p(x)$, the regret in continuous ranked probability score is $\int\{\widetilde{F}(t\mid x)-F(t\mid x)\}^2\,dt>0$, and the
regret in logarithmic score is infinite. None of these depends on the context size.
\end{proposition}

The price of a hard filter is a bias of the clean predictive distribution, its truncation, which more rows cannot
remove; the price of Theorem~\ref{thm:price} vanishes with $k$ when errors are detectable. The loss sits where the clean distribution has mass in the tails, that is, in skewed outcomes and in regions of high
variance. The proposition makes a prediction that needs no knowledge of $\mu$: on clean data, the coverage of a
filtered predictor equals the coverage without the filter times the share of rows kept. For a filter on the outcome
in front of the second version of TabPFN, the predicted coverages on the 13 tables at 64 and 256 rows are
\res{fchk:outcome:64:pred} and \res{fchk:outcome:256:pred}, and the observed ones \res{fchk:outcome:64:obs} and
\res{fchk:outcome:256:obs} (Table~\ref{app:tab:filter}). The opposite error is as costly: a cutoff above the size of the errors lets them pass, and the predictor learns the
contaminated distribution of what passed. Where the cutoff should sit depends on the table.

A filter and a model trained under contamination can be compared on two numbers: the expected energy score on
clean tasks, $r_0$, and on contaminated tasks, $r_1$. Any filter followed by any predictor is one predictor $Q$.

\begin{theorem}[Complete class]\label{thm:class}
Let $q_0$ and $q_1$ have finite first moments for almost every $C$, let $m_0$ and $m_1$ be mutually absolutely
continuous, and let $\E_{m_0}\mathcal{D}^2(q_0,q_1)<\infty$. For every predictor $Q$ with finite risks there is a weight
$\rho^*\in[0,1]$ such that $r_0(q_{\rho^*})\le r_0(Q)$ and $r_1(q_{\rho^*})\le r_1(Q)$.
\end{theorem}

The weight $\rho$ does for the trained model what the cutoff does for a filter, moving it along a tradeoff between
clean and contaminated risk, but the curve traced by $\rho$ is the frontier of what any procedure can achieve
(Theorem~\ref{app:thm:tradeoff}). The statement concerns the
kinds of error in the training prior, and the target $q_\rho$: a filter in front of a network that approximates its
target well can still beat a network that approximates $q_\rho$ poorly.

\iflocal
\para{Moderate errors.} With of the order of $\sqrt{k}$ bad rows, their bias is comparable to the sampling error
\citep{rieder1994,bickel1984}. Every asymptotically linear estimator of a parametric model, a filter with a fixed
cutoff included, buys less bias with clean variance at a fixed rate, and the trained target attains the best
achievable risks (Theorems~\ref{app:thm:exchange} and~\ref{app:thm:attain}).
\fi

\section{Training with Errors in the Context}\label{sec:method}

\para{The error layer.} Training tables are synthetic, with one outcome, at most 16 covariates, 64 query rows and
a context of 16 to 512 rows. With probability $\rho$ the context passes through one of three kinds of error, chosen
with equal probabilities. Row errors move the outcome in $2\%$ to $40\%$ of the rows by 3 to 20 robust standard
deviations. In half of the tables all of them go in one direction, and otherwise their signs are random. Scattered
errors move each outcome independently, with a probability drawn between $2\%$ and $15\%$, by 3 to 12 robust
standard deviations with a random sign. Covariate errors set one or two covariates in $2\%$ to $15\%$ of the rows to
their mean plus or minus 4 to 8 standard deviations, or flip them when they are binary. Shares and sizes are drawn
anew for each table, so the network is never told how many errors there are or how large. The clean tables come in
equal parts from our own generator of structural causal models and from that released with \ticl{}.

\para{Three models.} For \tpfn{} \citep{jager2026} we continue the pretraining of the released weights for 1,000
steps of 8 tables with the loss of the original training and $\rho=0.7$. This takes \res{train:tpfn:minutes}
minutes on one GPU. For \ticl{} \citep{qu2026} we do the same for 4,000 steps of 32 tables with $\rho=0.35$, in
\res{train:ticl:minutes} minutes. In $30\%$ of its clean training tables the outcome is first given a heavy or skewed
tail by a monotone transform, so that a long tail is not by itself read as a sign of errors. The outcome is scaled by
the mean and standard deviation of the context, as in the released package.
The third model is a diffusion model with 14.6 million parameters, of the general kind of \citet{kim2026}. It reads
a table cell by cell and samples the outcomes of a query row. We train it from scratch twice for 60,000 steps with
the same settings, once with $\rho=0.4$ and once with $\rho=0$. The pair isolates the effect of the prior from that
of further training. Appendix~\ref{app:details} gives the details.

\section{Experiments}\label{sec:experiments}

\begin{figure*}[t]
\centering
\includegraphics[width=0.78\textwidth]{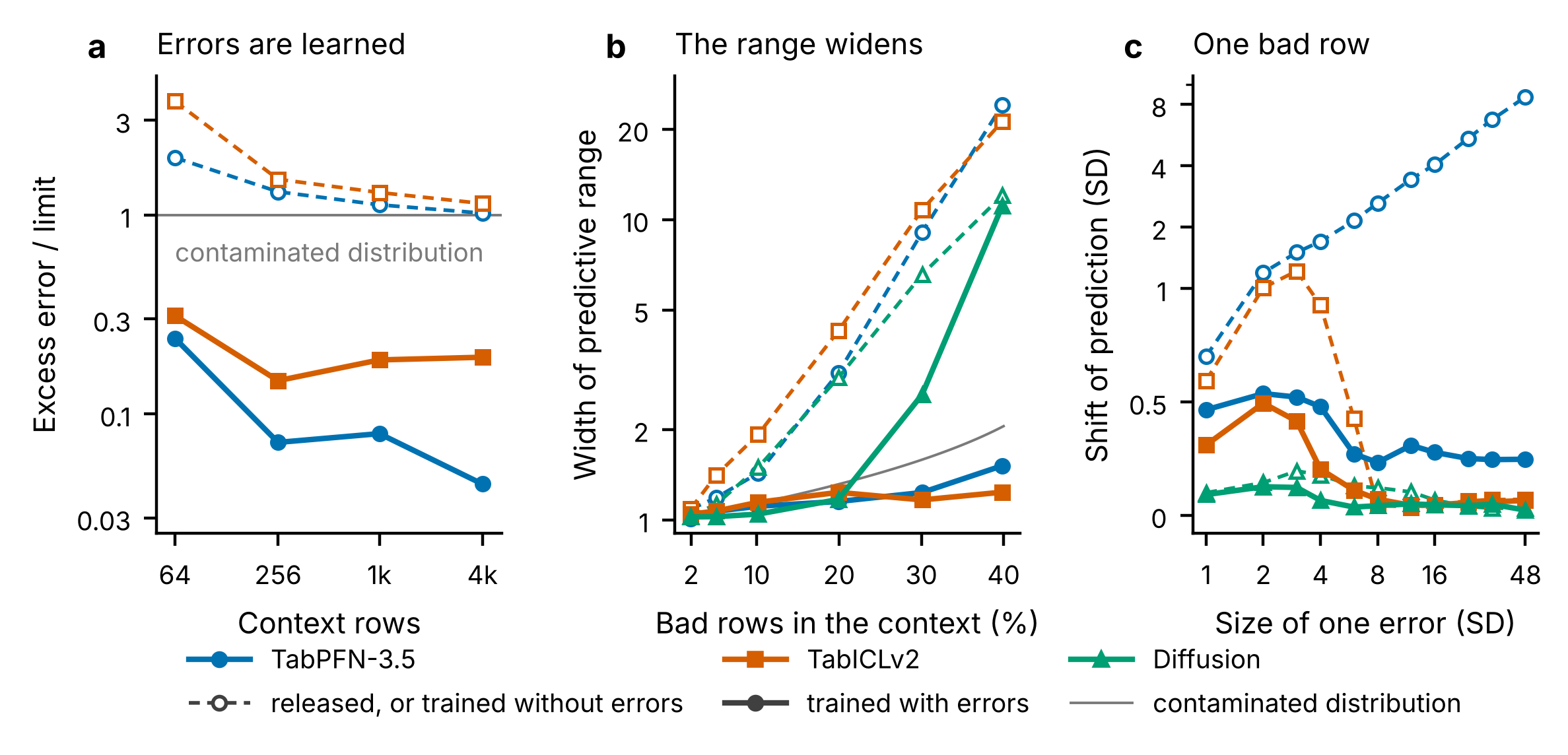}
\caption{What errors in the context do to a model, before and after training with errors. (a) Excess error under
$20\%$ gross errors over the limit of Proposition~\ref{prop:recorded}, on the \res{ncommon} tables with at least
4,000 rows. (b) Interquartile range of the predictive distribution relative to clean contexts; 256 rows, errors of 16
standard deviations, random signs; thin line: contaminated distribution of a normal outcome. (c) Shift of the predictive median
at the covariates of a single row whose outcome is raised; 256 rows, median over tables.}
\label{fig:released}
\end{figure*}

\subsection{Setup}\label{sec:setup}

\para{Tables and protocol.} The development tables are the 13 regression tasks of TabArena
\citep{erickson2025}, each with its first official split. The confirmation tables are the \res{ho:ntab} tasks of
\ctr{} \citep{fischer2023} that remain when the ten sharing their source data with a TabArena table are removed
(Table~\ref{app:tab:hodata}, which also describes their split). A third set of \res{gr:ntab} tables from \citet{grinsztajn2022} enters
only at the end (Table~\ref{app:tab:grindata}). Contexts of 64 and 256 rows are drawn five times from the training part,
and on the development tables contexts of 1,000 and 4,000 rows are drawn three times. Every method sees the same contexts and is scored on the same test rows, at most
500 for each table. Tables with more than 16 covariates keep the 16 that are most correlated with the outcome in the
training part. Errors are put into the context only. In the main conditions, $10\%$ or $20\%$ of the context
outcomes are moved by a fixed number of standard deviations of the clean outcome, with random signs unless stated
otherwise. Gross errors have size 8. These errors are of the kind the models were trained on, with sizes and shares
inside the training ranges; Section~\ref{sec:multi} adds kinds that were not.

\para{Baselines.} Besides the released models, the baseline is a residual filter in front of \tpfn{}. Residuals are
computed out of fold with the same model in five folds. Rows whose residual lies more than $c$ robust standard
deviations from the median are dropped, and the model predicts from the rest. We use $c=3.5$, $5$ and $8$, and the
adaptive cutoff of \citet{gervini2002}, which compares the tail of the residuals with the normal one.

\para{Scores.} Outcomes are scaled by the standard deviation of the training part and scored by the continuous
ranked probability score. For a pair of methods we report the geometric mean over tables of the ratio of mean
scores, the number of tables won, and the $p$ value of a signed rank test on the logarithms.

\para{Protocol.} The criteria of success for each stage were fixed before its results (Appendix~\ref{app:sec:rules}).
The recipe for \ticl{} was revised after the confirmation tables, on both sets, and tested on the last tables, which
confirm \tpfn{} a second time.

\subsection{Released Models Follow the Contaminated Distribution}\label{sec:released}

\begin{table*}[t]
\caption{Error index on the 13 TabArena regression tables (released \ticl{} on clean contexts $=100$, lower is
better). Columns $10\%$ and $20\%$: share of context outcomes moved by 8 standard deviations; last two columns:
$10\%$ moved by 3 standard deviations, with random signs and all in one direction.}
\label{tab:main}
\vskip 0.1in
\centering\small
\setlength{\tabcolsep}{4.5pt}
\begin{tabular}{lccccccccccc}
\toprule
 & \multicolumn{5}{c}{256 context rows} & & \multicolumn{5}{c}{64 context rows}\\
\cmidrule(lr){2-6}\cmidrule(lr){8-12}
 & Clean & $10\%$ & $20\%$ & $10\%$ at 3 & one way & & Clean & $10\%$ & $20\%$ & $10\%$ at 3 & one way\\
\midrule
TabICLv2 & 100.0 & 138.3 & 209.1 & 116.4 & 121.9 & & 100.0 & 188.4 & 286.6 & 127.7 & 131.0\\
\quad trained without errors & 101.1 & 134.2 & 202.3 & 116.6 & 121.7 & & 97.6 & 138.1 & 212.8 & 115.2 & 117.1\\
\quad trained with errors & 101.1 & 108.8 & 114.4 & 107.5 & 107.8 & & 97.7 & 105.5 & 115.5 & 106.8 & 107.3\\
\addlinespace
TabPFN-3.5 & 96.6 & 124.4 & 189.5 & 110.4 & 116.5 & & 98.0 & 125.2 & 192.0 & 112.6 & 114.8\\
\quad filter at 3.5 & 102.4 & 101.4 & 102.5 & 104.8 & 103.2 & & 106.4 & 103.4 & 106.0 & 106.9 & 106.9\\
\quad filter at 5 & 100.3 & 99.7 & 101.4 & 102.2 & 103.2 & & 104.1 & 101.9 & 119.8 & 109.3 & 109.5\\
\quad filter at 8 & 99.5 & 100.1 & 114.2 & 104.0 & 107.4 & & 100.4 & 108.2 & 164.8 & 110.0 & 112.5\\
\quad trained with errors & 98.9 & 101.8 & 104.5 & 101.9 & 102.5 & & 99.3 & 103.1 & 109.0 & 107.5 & 106.4\\
 
\bottomrule
\end{tabular}
\end{table*}

Proposition~\ref{prop:recorded} predicts the excess error of a consistent predictor from the share and the size of
the errors and from its score on clean contexts. Figure~\ref{fig:released}(a) divides the observed excess, the mean
score with errors minus the mean score on clean contexts, by this prediction. For \tpfn{} under $20\%$ gross errors
the ratio is \res{rec:64:TabPFN35:rows_20}, \res{rec:256:TabPFN35:rows_20}, \res{rec:1000:TabPFN35:rows_20} and
\res{rec:4000:TabPFN35:rows_20} at 64, 256, 1,000 and 4,000 rows. Over four
combinations of share and size, the ratios at 4,000 rows lie between \res{recminr:4000:TabPFN35} and
\res{recmaxr:4000:TabPFN35} for \tpfn{} and between \res{recminr:4000:TabICLv2} and \res{recmaxr:4000:TabICLv2} for
\ticl{} (Table~\ref{app:tab:recorded}). In score, both models approach the contaminated distribution from above. Agreement in score does not show
convergence of the distribution; on synthetic tables with known $F$, $\int(Q_k-G)^2$ falls at 4,000 rows to
\res{conv:TabPFN35:10:4000:G} and \res{conv:TabPFN35:20:4000:G} of $\int(F-G)^2$ for \tpfn{} and to
\res{conv:TabICLv2:10:4000:G} and \res{conv:TabICLv2:20:4000:G} for \ticl{} (Table~\ref{app:tab:conv}).

The other panels look at the predictive distribution itself. With random signs, the released models widen their
interquartile range by factors of \res{width:TabPFN35:10} and \res{width:TabPFN35:20} (\tpfn{}) and
\res{width:TabICLv2:10} and \res{width:TabICLv2:20} (\ticl{}) when $10\%$ and $20\%$ of 256 rows are wrong. This is
more than the contaminated distribution itself. At 4,000 rows,
the intervals of \tpfn{} with nominal level $90\%$ cover \res{cov:4000:TabPFN35:rows_10} and
\res{cov:4000:TabPFN35:rows_20} of the clean test outcomes, where the proposition gives one. After a single bad row, \ticl{} ignores a gross error, while \tpfn{} follows it at that row's covariates
(\res{local:TabPFN35:48} standard deviations for an error of 48).

The models trained with errors stay at a fraction of the limit, \res{rec:256:TabPFN35_ft:rows_20} and
\res{rec:4000:TabPFN35_ft:rows_20} of it for \tpfn{} at 256 and 4,000 rows. Their interquartile range grows by
factors of \res{width:TabPFN35_ft:20} and \res{width:TICL_fc:20} at $20\%$ bad rows, less than the contaminated distribution
itself.  The diffusion model trained with errors keeps its range up to
$20\%$ bad rows, the largest share in its training prior (factor \res{width:scm_nx:20}). Beyond it the range
gives way (\res{width:scm_nx:30} at $30\%$).

\subsection{Main Results}\label{sec:main}

\begin{figure}[t]
\centering
\includegraphics[width=0.76\columnwidth]{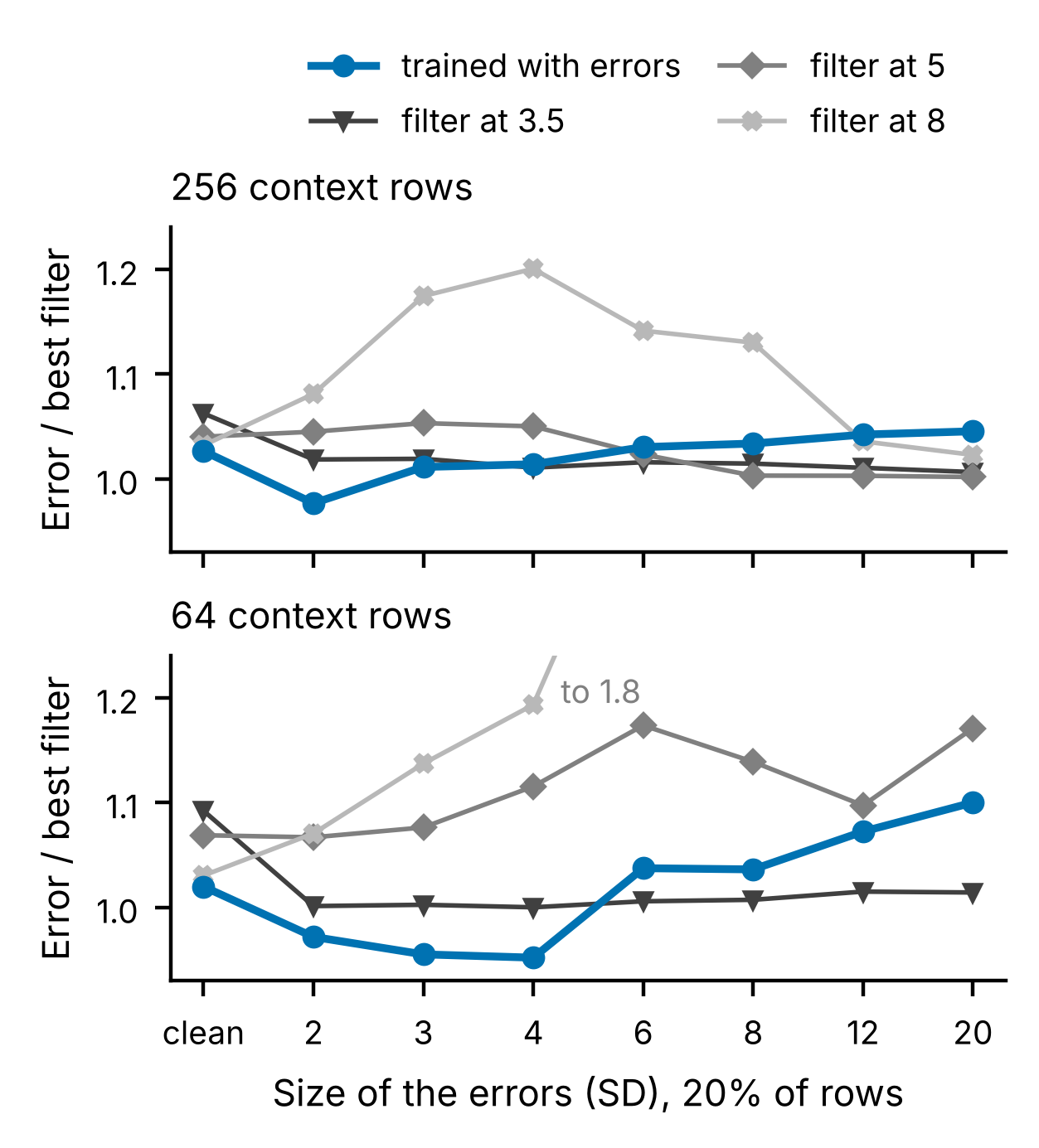}
\caption{Error relative to the best of four choices made with knowledge of the errors (\tpfn{} with no filter and
with filters at 3.5, 5 and 8), when $20\%$ of the context outcomes are off by the size on the horizontal axis.}
\label{fig:sweep}
\end{figure}

Table~\ref{tab:main} gives the main comparison. At 256 rows the score of the released \tpfn{} rises by
\res{loss:256:TabPFN35:rows_10}\% and \res{loss:256:TabPFN35:rows_20}\% when $10\%$ and $20\%$ of the outcomes are
off by 8 standard deviations, and that of \ticl{} by \res{loss:256:TabICLv2:rows_10}\% and
\res{loss:256:TabICLv2:rows_20}\%. After training with errors the increases are \res{loss:256:TabPFN35_ft:rows_10}\%
and \res{loss:256:TabPFN35_ft:rows_20}\% for \tpfn{} and \res{loss:256:TICL_fc:rows_10}\% and
\res{loss:256:TICL_fc:rows_20}\% for \ticl{}. Against its released version, the trained \tpfn{} is
\res{r:256:ft/rel:rows_10:gain}\% and \res{r:256:ft/rel:rows_20:gain}\% better under the two conditions, on
\res{r:256:ft/rel:rows_20:wins} of 13 tables each, and the pattern at 64 rows is the same (coverage in Table~\ref{app:tab:cov}).

Training has a cost on clean tables. At 256 rows the trained \tpfn{} is \res{r:256:ft/rel:clean:cost}\% worse than
the released one, on \res{r:256:ft/rel:clean:losses} of 13 tables ($p=\res{r:256:ft/rel:clean:p}$), and the trained
\ticl{} is \res{r:256:fc/rel:clean:cost}\% worse ($p=\res{r:256:fc/rel:clean:p}$). Per table, \tpfn{} pays
\res{r:256:ft/rel:clean:medpct}\% at the median and \res{r:256:ft/rel:clean:maxpct}\% at worst, on \res{r:256:ft/rel:clean:maxtab}, where the
filters at 3.5 and 5 pay \res{r:256:trim/rel:clean:maxpct}\% and \res{r:256:trim5/rel:clean:maxpct}\% (Table~\ref{app:tab:pertable}). At 64 rows the ratios to the
released models are \res{r:64:ft/rel:clean} ($p=\res{r:64:ft/rel:clean:p}$) and \res{r:64:fc/rel:clean}
($p=\res{r:64:fc/rel:clean:p}$): the trained \ticl{} is the better one there.

\para{Tables held out from every choice.} On the \res{ho:ntab} confirmation tables at 256 rows, the trained \tpfn{}
has \res{ho:256:ft/rel:rows_10} and \res{ho:256:ft/rel:rows_20} times the error of the released model under $10\%$
and $20\%$ gross errors, lower \res{ho:256:ft/rel:gross:wintext}, and
costs \res{ho:256:ft/rel:clean:cost}\% on clean tables (at most \res{ho:256:ft/rel:clean:maxpct}\%), against
\res{ho:256:trim/rel:clean:cost}\% and \res{ho:256:trim5/rel:clean:cost}\% (at most \res{ho:256:trim/rel:clean:maxpct}\%
and \res{ho:256:trim5/rel:clean:maxpct}\%) for the filters at 3.5 and 5. The first recipe for \ticl{} cost
\res{ho:256:fc0/rel:clean:cost}\% on clean tables, more than the $3\%$ we had allowed, because a robust scaling made long
tails look like gross errors; the scaling of the released package brings the cost over both sets from
\res{tf:fc0:cleancost}\% to \res{tf:s2a:cleancost}\% (Table~\ref{app:tab:ticlfix}). On the \res{gr:ntab}
last tables the revised \ticl{} costs \res{gr:256:fc/rel:clean:cost}\% on clean tables and has
\res{gr:256:fc/rel:rows_10} and \res{gr:256:fc/rel:rows_20} times the error of the released model under $10\%$ and
$20\%$ gross errors, lower on \res{gr:256:fc/rel:rows_20:wins} of them; the trained \tpfn{} reaches
\res{gr:256:ft/rel:rows_10} and \res{gr:256:ft/rel:rows_20} there, at a cost of \res{gr:256:ft/rel:clean:cost}\%.
Of the \res{ho:nread} criteria fixed for the confirmation tables, \res{ho:nheld} held, and \res{gr:nheld} of those
for the last tables (Appendix~\ref{app:sec:rules}).

\para{The gain comes from the errors in the prior.} Twins of the trained \tpfn{} and \ticl{} saw the same synthetic
tables in the same order with the error layer switched off. Under $10\%$ and $20\%$ gross errors at 256 rows the twin
of \tpfn{} has \res{ho:256:ctrl35/rel:rows_10} and \res{ho:256:ctrl35/rel:rows_20} times the error of the released model
on the confirmation tables (\res{r:256:ctrl35/rel:rows_10} and \res{r:256:ctrl35/rel:rows_20} on the development
tables); on the development tables the twin of \ticl{} has \res{r:256:ctrl2/rel:rows_10} and
\res{r:256:ctrl2/rel:rows_20}, against \res{r:256:fc/rel:rows_10} and \res{r:256:fc/rel:rows_20} for its run with errors. The clean cost of the \tpfn{} twin,
\res{r:256:ctrl35/rel:clean:cost}\% and \res{ho:256:ctrl35/rel:clean:cost}\% on the two sets, is about half that of the
trained model. The diffusion model was trained from scratch; its twin with errors in the prior has
\res{r:256:nx/clean:rows_10:gain}\% lower error under $10\%$ gross errors than the twin without, on
\res{r:256:nx/clean:rows_10:wins} of 13 tables, and the two are equal on clean tables (ratio \res{r:256:nx/clean:clean},
$p=\res{r:256:nx/clean:clean:p}$).

\para{Against filters.} A residual filter in front of \tpfn{} removes gross errors as well as training does. At 256
rows the filters at 3.5 and 5 are \res{r:256:ft/trim:rows_20:cost}\% and \res{r:256:ft/trim5:rows_20:cost}\% ahead of
the trained model under $20\%$ gross errors ($p=\res{r:256:ft/trim:rows_20:p}$ and $\res{r:256:ft/trim5:rows_20:p}$).
They pay for it on clean tables, where they cost \res{r:256:trim/rel:clean:cost}\% and
\res{r:256:trim5/rel:clean:cost}\% against \res{r:256:ft/rel:clean:cost}\% for training. The lenient filter at 8 is
\res{r:256:ft/trim8:rows_20:gain}\% behind the trained model when a fifth of the rows are wrong. The adaptive cutoff
removes gross errors as well but costs most on clean tables, \res{ho:256:gy/rel:clean:cost}\% on the confirmation
tables and \res{r:4000:gy/rel:clean:cost}\% at 4,000 rows, since its normal reference reads heavy residual tails as errors.

\subsection{Which Filter?}\label{sec:which}

The gross errors of Table~\ref{tab:main} all have size 8, which flatters any filter whose cutoff lies below 8. We
therefore varied the size from 2 to 20 standard deviations at shares of $10\%$ and $20\%$. In each of the fifteen
settings, we call the best of \tpfn{} with no filter and with the three filters the oracle: the choice one would
make knowing the errors. Figure~\ref{fig:sweep} and Table~\ref{tab:regret} show the error of each fixed choice
relative to the oracle.

Every fixed choice loses somewhere. Without a filter the worst case is a factor of \res{reg:256:TabPFN35:worst2} at
256 rows. The filter at 3.5 is safe against errors of every size and loses \res{reg:256:TabPFN35_trim:worstpct1}\%
on clean tables. Among the filters, the one at 8 costs least on clean tables, and it loses
\res{reg:256:TabPFN35_trim8:worstpct1}\% when a fifth of the outcomes are off by 4 standard deviations, below its
cutoff. The filter at 5 is the best compromise at 256 rows, with a worst case of
\res{reg:256:TabPFN35_trim5:worstpct1}\%, and \res{reg:64:TabPFN35_trim5:worstpct1}\% at 64 rows. The trained model has no cutoff. Its worst case is
\res{reg:256:TabPFN35_ft:worstpct1}\% at 256 rows and \res{reg:64:TabPFN35_ft:worstpct1}\% at 64 rows, level with
the best fixed filter at each size. When a fifth of 64 rows are off by 2 to 4 standard deviations, it is ahead of every
filter\iflocal, in the moderate regime where Section~\ref{sec:theory} shows that a fixed cutoff cannot do well\fi.
\ifcsname res@ho:reg:256:TabPFN35_ft:worst\endcsname On the confirmation tables at 256 rows the worst cases of no
filter and of the filters at 3.5, 5 and 8 are \res{ho:reg:256:TabPFN35:worst}, \res{ho:reg:256:TabPFN35_trim:worst},
\res{ho:reg:256:TabPFN35_trim5:worst} and \res{ho:reg:256:TabPFN35_trim8:worst}, that of the adaptive cutoff
\res{ho:reg:256:TabPFN35_gy:worst}, and that of the trained model \res{ho:reg:256:TabPFN35_ft:worst}, the smallest of the
six.\fi

\subsection{Large Contexts}\label{sec:large}

The models were trained with contexts of at most 512 rows; Table~\ref{tab:big} tests them at 1,000 and 4,000 rows
on the tables that have that many. The released models are damaged as much as at 256 rows, and the gain from
training carries over. The trained \tpfn{} is at \res{r:1000:ft/rel:rows_10} and
\res{r:1000:ft/rel:rows_20} of the released one at 1,000 rows and at \res{r:4000:ft/rel:rows_10} and
\res{r:4000:ft/rel:rows_20} at 4,000 rows, on every table. Its cost on clean tables falls to
\res{r:1000:ft/rel:clean:cost}\% and \res{r:4000:ft/rel:clean:cost}\%, as Corollary~\ref{cor:price} leads one to
expect when errors become easier to tell from clean data. The cost of the filters stays where it was, at
\res{r:4000:trim5/rel:clean:cost}\% and \res{r:4000:trim/rel:clean:cost}\% at 4,000 rows, as
Proposition~\ref{prop:filter} says.

The trained \ticl{} keeps its gain at these sizes, at \res{r:4000:fc/rel:rows_20} of the released model under
$20\%$ gross errors. Its cost on clean tables, however, grows with the context, from
\res{c7:256:fc/rel:clean:cost}\% at 256 rows to \res{c7:4000:fc/rel:clean:cost}\% at 4,000 on the same
\res{ncommon} tables (Table~\ref{app:tab:size}). The theory predicts the opposite for the target, so here the network
does not follow its target; further training on contexts of up to 2,048 rows did not change this (run S2b in
Table~\ref{app:tab:ticlfix}). \tpfn{} does not show this.

\subsection{Other Settings, and Where Protection Ends}\label{sec:multi}

\para{Several outcomes.} A model for one outcome predicts several by chaining \citep{spyromitros2016}. Errors in
single cells then enter every later link as errors in covariates. On nine tables with 3 to 12 outcomes (Table~\ref{tab:multi}),
the chain of released \tpfn{} models loses \res{mloss:TabPFN_AR_35:rows_10}\% and \res{mloss:TabPFN_AR_35:cells_10}\% in
energy score under errors in $10\%$ of the rows and of the cells, and the chain of trained models
\res{mloss:TabPFN_AR_35ft:rows_10}\% and \res{mloss:TabPFN_AR_35ft:cells_10}\%. It is level with the best cell filter under errors (ratios
\res{m:ft/trim5:rows_10} and \res{m:ft/trim5:cells_10}) and \res{m:ft/trim5:clean:gain}\% ahead of it on clean tables
(\res{m:ft/trim5:clean:wins} of 9 tables, $p=\res{m:ft/trim5:clean:p}$).

\para{Errors of other kinds.} Four conditions were scored only after development: $5\%$ of outcomes in the wrong
unit (multiplied or divided by 2.2), $3\%$ with a misplaced decimal point, $10\%$ of rows with a gross error in the
main covariate, and $5\%$ of covariate cells off by 6 standard deviations. Under the multiplicative errors, which
were not in the training prior, the trained \tpfn{} is at \res{r:256:ft/rel:unit5} and
\res{r:256:ft/rel:dec3} of the released one at 256 rows ($p=\res{r:256:ft/rel:unit5:p}$ and
$\res{r:256:ft/rel:dec3:p}$), and the trained \ticl{} at \res{r:256:fc/rel:unit5} and \res{r:256:fc/rel:dec3}.
Covariate errors were in the training prior, yet the model gained nothing against them. Its ratios are
\res{r:256:ft/rel:xerr_10} and \res{r:256:ft/rel:xcells5_6}, equal to its cost on clean tables
(Table~\ref{app:tab:kinds}).

\para{Where protection ends.} When all errors go in one direction, the released models are biased, by \res{bias:TabPFN35:30} and \res{bias:TabICLv2:30} standard deviations when
$30\%$ of 256 rows are raised by 16. Training reduces the bias as far as its prior went. Two \ticl{} runs differ
only in their row errors: at most $20\%$ of the rows with random signs in one, up to $40\%$ in the other, in one
direction half of the time. Their biases at $40\%$ bad rows are \res{bias:TICL_main:40}
and \res{bias:TICL_brk:40}. The breakdown point of a trained model is set by its prior.

\section{Discussion}\label{sec:discussion}

Gross errors in the context raise the error of the released models by \res{loss:256:TabPFN35:rows_10}\% to
\res{loss:256:TabICLv2:rows_20}\% at 256 rows (Table~\ref{tab:main}), and a longer context makes them reproduce the
errors more faithfully (Figure~\ref{fig:released}). Robustness has to be built into the training prior, as a model of
how the recorded data differ from the data to be predicted. Once built in, \tpfn{} learned it in \res{train:tpfn:minutes} minutes.

A well chosen residual filter removes gross errors about as well as training, but its cutoff has to be chosen,
its clean cost stays at \res{r:4000:trim5/rel:clean:cost}\% to \res{r:4000:trim/rel:clean:cost}\% at 4,000 rows against
\res{r:4000:ft/rel:clean:cost}\%, a cutoff chosen from the data costs more, and it needs six forward passes. The theory
gives each filter a weight whose target matches or beats it under the prior, and the networks reach parity with
the best filter.

Protection reaches roughly as far as the training prior, in the share of bad rows and in
their kind. Multiplicative errors were covered by a prior that had none, and covariate errors were
not covered by a prior that had them. 

\section*{Impact Statement}

This paper presents work whose goal is to advance the field of machine learning. A predictor that tolerates recording
errors may be applied to data from medicine and other fields where tables are small and errors are common. The same
tolerance could hide problems of data quality that ought to be corrected at the source. A model of this kind should
accompany the inspection of the data, not replace it.

\section*{AI Disclosure Statement}

Generative AI was used substantively in this work. A large language model assistant (Claude, Anthropic) was used to
develop the theoretical results and to draft their proofs, and to design the experiments. It wrote the code for the
training, the synthetic prior, the baselines and the evaluation, ran and analyzed the experiments, searched the
literature, and drafted and edited the manuscript. Verification so far consists of four checks. The closed forms of
the theoretical results were checked by numerical integration and simulation, as reported in the appendix. The
criteria of success for each experiment were written down before its results were seen. Every number in the text
and tables is generated from the result files by a script. Every reference was checked against its arXiv or
publisher record for authors, title and venue.
\ifdraft
{\itshape To be completed by the author before submission: a description of the author's own verification of the
proofs, the code, the results and the references, which the policy of the conference places under the author's full
responsibility.}
\fi

\bibliography{refs}
\bibliographystyle{\bibsty}

\newpage
\appendix
\onecolumn
\section{The Training Target and the Price of Robustness}\label{app:sec:price}

This appendix proves the results of Section~\ref{sec:theory} and states the further results to which that section
refers. Under the training prior the context $C$ has density $m_\rho=(1-\rho)\,m_0+\rho\,m_1$, and we write
$a=\rho/(1-\rho)$ and $L(C)=m_1(C)/m_0(C)$, so that $\pi_0(C)=1/\{1+aL(C)\}$.

\begin{lemma}\label{app:lem:mix}
For almost every $C$ under $m_\rho$, $\;q_\rho(y\mid C)=\pi_0(C)\,q_0(y\mid C)+\{1-\pi_0(C)\}\,q_1(y\mid C)$.
\end{lemma}
\begin{proof}
$m_\rho(C)\,q_\rho(y\mid C)=(1-\rho)\,m_0(C)\,q_0(y\mid C)+\rho\,m_1(C)\,q_1(y\mid C)$; divide by $m_\rho(C)$.
\end{proof}

\begin{proof}[Proof of Proposition~\ref{prop:target}]
Conditionally on $C$, the query outcome $Y^*$ has density $q_\rho(\,\cdot\mid C)$ under the training prior, and the
scoring rule is strictly proper, so $q_\rho$ minimizes the expected score, uniquely up to null sets.
Lemma~\ref{app:lem:mix} gives the form of $q_\rho$.
\end{proof}

The three training losses of Section~\ref{sec:method} fit the proposition as follows. The negative logarithm of the
predicted probability of the bin that contains the outcome is the logarithmic score of the binned distribution, and its
minimizer is $q_\rho$ binned. The pinball loss at level $u$ is minimized by the quantile of $q_\rho$ at level $u$, and
twice its average over a fine grid of levels is the continuous ranked probability score up to discretization. For a
conditional diffusion model, the minimizer of the denoising objective at each noise level is the score of
$q_\rho(\,\cdot\mid C)$ convolved with the noise kernel, by the identity of \citet{vincent2011} applied conditionally
on $C$. The reverse process therefore samples from $q_\rho(\,\cdot\mid C)$.

\begin{proof}[Proof of Theorem~\ref{thm:price}]
Fix $C$ with $m_0(C)>0$ and write $q_j$ for $q_j(\,\cdot\mid C)$ and $\pi_0$ for $\pi_0(C)$, so that $\pi_0>0$. By
Lemma~\ref{app:lem:mix}, $q_\rho-q_0=(1-\pi_0)(q_1-q_0)$.

\emph{Energy score.} For $Y\sim P$, expanding the definition gives $d_{\ES}(P,Q)=\E\{\ES(Q,Y)-\ES(P,Y)\}=\tfrac12\mathcal{D}^2(P,Q)$
when $P$ and $Q$ have finite first moments. The energy distance is a quadratic form in the signed measure $P-Q$,
$\mathcal{D}^2(P,Q)=-\iint\|u-v\|\,d(P-Q)(u)\,d(P-Q)(v)$, so
$\mathcal{D}^2(q_0,q_\rho)=(1-\pi_0)^2\mathcal{D}^2(q_0,q_1)$. Taking the expectation under $m_0$ gives the identity.

\emph{Logarithmic score.} Here $d_S(q_0,q_\rho)=\KL(q_0\,\|\,q_\rho)$. Since $q_\rho\ge\pi_0q_0$,
$\log(q_0/q_\rho)\le-\log\pi_0$ wherever $q_0>0$, and integrating against $q_0$ gives
$\KL(q_0\|q_\rho)\le-\log\pi_0<\infty$. Convexity of $Q\mapsto\KL(P\|Q)$ gives
$\KL(q_0\|q_\rho)\le\pi_0\KL(q_0\|q_0)+(1-\pi_0)\KL(q_0\|q_1)=(1-\pi_0)\KL(q_0\|q_1)$. For the lower bound, the
inequality of Pinsker gives $\KL(q_0\|q_\rho)\ge2\TV^2(q_0,q_\rho)$, and $\TV(q_0,q_\rho)=(1-\pi_0)\TV(q_0,q_1)$ by the
first display. Taking expectations under $m_0$ completes the proof.
\end{proof}

Let
$A_k=\int\sqrt{m_0m_1}$ be the Hellinger affinity between the two distributions of the context.

\begin{corollary}[Uniform and detection bounds]\label{cor:price}
Under the conditions of Theorem~\ref{thm:price}, for every $k$ and every kernel $K_\gamma$:
\begin{enumerate}
\item[(i)] $R_k(\log)\le\log\{1/(1-\rho)\}$;
\item[(ii)] $R_k(\log)\le2\sqrt a\,A_k$, and $R_k(\ES)\le\tfrac12B\sqrt a\,A_k$ if $\mathcal{D}^2(q_0,q_1)\le B$;
\item[(iii)] if a test of clean against contaminated contexts based on $C$ has error probabilities $\alpha_k$ and
$\beta_k$, then $A_k\le\{2(\alpha_k+\beta_k)\}^{1/2}$, so $R_k(\log)\le2\{2a(\alpha_k+\beta_k)\}^{1/2}$.
\end{enumerate}
\end{corollary}
\begin{proof}[Proof of Corollary~\ref{cor:price}]
Note that $-\log\pi_0=\log(1+aL)$ and $1-\pi_0=aL/(1+aL)$, with $L=m_1/m_0$.
(i) By Theorem~\ref{thm:price}, $R_k(\log)\le\E_{m_0}\log(1+aL)$. By Jensen's inequality and
$\E_{m_0}L=\int_{\{m_0>0\}}m_1\le1$, this is at most $\log(1+a)=\log\{1/(1-\rho)\}$.
(ii) Since $\log(1+u)\le2\sqrt u$ for $u\ge0$ and $\E_{m_0}\sqrt L=A_k$, $R_k(\log)\le2\sqrt a\,A_k$. For the energy
score, $(1-\pi_0)^2\le\min(1,aL)\le\sqrt{aL}$, so $R_k(\ES)\le\tfrac12B\sqrt a\,\E_{m_0}\sqrt L=\tfrac12B\sqrt a\,A_k$.
(iii) Le Cam's inequality gives $A_k\le\{1-\TV^2(m_0,m_1)\}^{1/2}\le\{2(1-\TV(m_0,m_1))\}^{1/2}$, and
$1-\TV(m_0,m_1)$ is the smallest value of $\alpha_k+\beta_k$ over all tests \citep[Section~2.4]{tsybakov2009}.
Substituting in (ii) gives the bound.
\end{proof}

The bound $-\log\pi_0(C)$ in Theorem~\ref{thm:price} is the regret of a Bayesian mixture against one of its
components under the logarithmic score, here the clean component with prior weight $1-\rho$
\citep[Chapter~9]{cesabianchi2006}; what Theorem~\ref{thm:price} adds is that the weight is the posterior one,
$\pi_0(C)$, which tends to one when the contamination can be detected, and the matching lower bound.

\begin{example}[Gross errors in a location model: exponentially small price]\label{app:ex:gross}
Let $Y_i=\theta+U_i$ with any prior on $\theta$. In clean tasks the $U_i$ are independent with distribution $G_0$; in
contaminated tasks they are independent with distribution $(1-\varepsilon)G_0+\varepsilon G_1$, where $\varepsilon$ may be
random with $\varepsilon\ge\varepsilon_{\min}>0$. The differences $V_j=Y_{2j}-Y_{2j-1}$, $j=1,\dots,\lfloor k/2\rfloor$,
are independent and free of $\theta$. Suppose a set $B$ has $\Prob(V_j\in B)=p_0$ in clean tasks and at least
$p_1>p_0$ in contaminated tasks; for $G_1$ with heavier tails than $G_0$, $B=\{v:|v|>c\}$ works. The test that rejects
the hypothesis of a clean context when the share of $j$ with $V_j\in B$ exceeds $(p_0+p_1)/2$ has, by Hoeffding's inequality,
$\alpha_k+\beta_k\le2\exp\{-\lfloor k/2\rfloor\Delta^2/2\}$ with $\Delta=p_1-p_0$. Corollary~\ref{cor:price}(iii) gives
\[
R_k(\log)\le4\sqrt{a}\,\exp\bigl\{-\lfloor k/2\rfloor\,\Delta^2/4\bigr\}.
\]
\end{example}

\begin{remark}[The constant in Corollary~\ref{cor:price}(i) cannot be improved]\label{app:rem:sharp}
Let $Y_i\mid\theta\sim N(\theta,1)$ with $\theta\sim N(0,v)$, and let contaminated tasks shift every context outcome
by $\delta$. Clean and contaminated contexts are Gaussian with the same covariance and means $0$ and
$\delta\mathbf{1}$, so $A_k=\exp[-\delta^2/\{8(v+1/k)\}]$, which tends to $1$ as $v\to\infty$: under a diffuse prior
the context cannot reveal the shift, and $\pi_0\approx1-\rho$. The two predictive distributions are normal with equal variance
and means $\delta vk/(1+vk)$ apart. Letting $\delta\to\infty$ with $v/\delta^2\to\infty$, $q_\rho$ becomes a mixture
of two separated normals with weights $1-\rho$ and $\rho$, and $\KL(q_0\|q_\rho)\to\log\{1/(1-\rho)\}$. Systematic
errors that look like a different clean task are the costly case.
\end{remark}

Table~\ref{app:tab:sim} evaluates Theorem~\ref{thm:price} and Corollary~\ref{cor:price} by simulation in the normal location model with $\rho=0.4$, with
3000 clean tasks per row and posterior quantities obtained by numerical integration. With gross errors, where each
context outcome is replaced by a draw from $N(\theta,8^2)$ with probability $0.1$, the price is below $0.1\%$ of the
clean score for $k\ge2$. With an undetectable shift ($\delta=3$, $v=400$) it is $30\%$ to $53\%$ and does not decay.
The simulated price agrees with the identity of Theorem~\ref{thm:price} within simulation error.

\begin{table}[ht]
\centering\small
\caption{Price of robustness in the normal location model, $\rho=0.4$; the bound of Corollary~\ref{cor:price}(i) is $0.511$.
Standard errors of the price in logarithmic score are at most $0.002$ (gross) and $0.009$ (shift).}\label{app:tab:sim}
\vskip 0.1in
\begin{tabular}{llrrrrr}
\toprule
Contamination & $k$ & $R_k(\log)$ & $\E_{m_0}(-\log\pi_0)$ & $R_k(\CRPS)$, simulated & Theorem~\ref{thm:price} & \% of clean score\\
\midrule
Gross & 1 & 0.0104 & 0.496 & 0.0085 & 0.0065 & 1.14\\
 & 4 & 0.0001 & 0.417 & $-0.0002$ & 0.0008 & $-0.04$\\
 & 16 & 0.0008 & 0.213 & 0.0004 & 0.0001 & 0.07\\
 & 64 & 0.0000 & 0.014 & 0.0000 & 0.0000 & 0.00\\
\midrule
Shift & 1 & 0.255 & 0.509 & 0.240 & 0.242 & 30.5\\
 & 4 & 0.347 & 0.508 & 0.291 & 0.282 & 46.3\\
 & 16 & 0.362 & 0.510 & 0.288 & 0.297 & 49.3\\
 & 64 & 0.372 & 0.510 & 0.297 & 0.301 & 52.3\\
\bottomrule
\end{tabular}
\end{table}

\section{A Clean Prior and the Contaminated Distribution}\label{app:sec:recorded}

\begin{proof}[Proof of Proposition~\ref{prop:recorded}]
For a distribution function $Q$ with finite mean and a real number $y$,
$\CRPS(Q,y)=\int\{Q(t)-1(y\le t)\}^2\,dt$. If $Y$ has distribution function $F$, then
$\E\{Q(t)-1(Y\le t)\}^2=\{Q(t)-F(t)\}^2+F(t)\{1-F(t)\}$ for every $t$, so that
\[
\E\{\CRPS(Q,Y)-\CRPS(F,Y)\}=\int\{Q(t)-F(t)\}^2\,dt
\]
\citep{gneiting2007}. Fix $x$ and write $F$, $H$, $G$ and $Q_k$ for $F(\cdot\mid x)$, $H(\cdot\mid x)$,
$G(\cdot\mid x)$ and $Q_k(\cdot\mid x)$. Since $Y$ is independent of the context, the display applies conditionally on
$Q_k$. Write $\|\cdot\|$ for the norm of square integrable functions of $t$. Since $G-F=\varepsilon(H-F)$, and
$|H-F|\le1$ is integrable when both distributions have finite means, $\|G-F\|=\varepsilon\|H-F\|<\infty$. By the triangle
inequality $\bigl|\,\|Q_k-F\|-\|G-F\|\,\bigr|\le\|Q_k-G\|$, which tends to zero in probability. This is the first
statement.

For the explicit forms let $Y$, $Y'$ and $Y''$ have distribution function $F$, let $V$ and $V'$ have distribution
function $H$, and let all five be independent. The energy distance identity \citep{szekely2013} gives
\[
\int\{H(t)-F(t)\}^2\,dt=\E|Y-V|-\tfrac12\E|Y-Y'|-\tfrac12\E|V-V'| .
\]
An erroneous outcome is a clean outcome plus a shift: $V$ has the distribution of $Y''+S$, with $S$ independent of $Y''$.
Write $D=Y-Y''$, the difference of two independent clean outcomes; it has the distribution of $Y-Y'$ and is symmetric about
zero. If $S=\pm\delta$ with equal probabilities, then $\E|Y-V|=\E|D-S|=\E|D+\delta|$, and $V-V'$ has the distribution of
$D+S-S'$, where $S'$ is an independent copy of $S$ and $S-S'$ equals $0$, $2\delta$ and $-2\delta$ with probabilities
$\tfrac12$, $\tfrac14$ and $\tfrac14$, so that $\E|V-V'|=\tfrac12\E|D|+\tfrac12\E|D+2\delta|$. Substitution gives
$\E|D+\delta|-\tfrac14\E|D+2\delta|-\tfrac34\E|D|$. If $S=\delta$ always, $V-V'$ has the distribution of $D$ and the value is
$\E|D+\delta|-\E|D|$. If $F$ is concentrated on an interval of length at most $\delta$, then $|D|\le\delta$, so
$\E|D+\delta|=\delta$ and $\E|D+2\delta|=2\delta$ because $\E D=0$. With $c(x)=\tfrac12\E|D|$, the expected score
$\E\,\CRPS(F,Y)=\E|Y-Y'|-\tfrac12\E|Y-Y'|$ of $F$ on its own outcomes, the two values are $\delta/2-3c(x)/2$ and
$\delta-2c(x)$.

For the interval, take errors of both signs, $\delta$ at least the length of an interval that carries $F$, and $F$
continuous. Then $H$ has half of its mass below that interval and half above it, and on the interval
$G(t)=\varepsilon/2+(1-\varepsilon)F(t)$. If $\varepsilon\ge\alpha$, the quantile of $G$ at level $\alpha/2$ lies at
or below the interval and the quantile at level $1-\alpha/2$ at or above it, so the central interval of $G$ contains
every clean outcome. If $\varepsilon<\alpha$, the two quantiles are the quantiles of $F$ at the levels
$u=(\alpha-\varepsilon)/\{2(1-\varepsilon)\}$ and $1-u$, between which $F$ has mass
$1-2u=(1-\alpha)/(1-\varepsilon)$.
\end{proof}

The same calculation, with $x$ fixed and the notation of the proof, gives the quartiles. For $\varepsilon<\tfrac12$
the lower quartile of $G$ is the quantile of $F$ at level $(\tfrac14-\varepsilon/2)/(1-\varepsilon)$. The
interquartile range of the contaminated distribution is therefore the range of $F$ between that level and its complement. For a normal clean distribution and $\varepsilon=0.2$ it is
\res{chk:20:8:iqrf} times the clean interquartile range. If all errors go upward and exceed the range of $F$, then $G(t)=(1-\varepsilon)F(t)$ on the clean range, and for
$\varepsilon<\tfrac12$ the median of $G$ is the quantile of $F$ at level $1/\{2(1-\varepsilon)\}$. For the logarithmic
score, when densities $f$ and $g$ exist, the recorded density satisfies $g\ge(1-\varepsilon)f$, and therefore
$\KL(F\,\|\,G)\le\log\{1/(1-\varepsilon)\}$.

\begin{example}[A normal working model]\label{app:ex:working}
Let the clean prior be confined to normal distributions at $x$. The contaminated distribution then lies outside its support. The posterior concentrates at the normal distribution closest to $G(\cdot\mid x)$ in relative entropy \citep{kleijn2006}, which
has the mean and the variance of $G(\cdot\mid x)$. For errors of $\pm\delta$ added to an outcome from $N(\mu,\sigma^2)$, these are $\mu$ and
$\sigma^2+\varepsilon\delta^2$. The expected score of the forecast $N(\mu,s^2)$ for an outcome from
$N(\mu,\sigma^2)$ is $(\sigma/\sqrt{\pi})\{\sqrt{2(1+r^2)}-r\}$ with $r=s/\sigma$, so the errors multiply the score by
$\sqrt{2(1+r^2)}-r$ with $r^2=1+\varepsilon\delta^2/\sigma^2$. For $\delta=8\sigma$ and $\varepsilon=0.1$ and $0.2$ the
factors are \res{chk:work:10:closed} and \res{chk:work:20:closed}, against \res{chk:work:10:rec} and
\res{chk:work:20:rec} for a predictor that learns the contaminated distribution. A parametric prior with thin tails absorbs the
errors into its variance, which is the classical conflict between a normal model and outliers \citep{ohagan1979}. A
rich prior isolates them in satellites and loses less.
\end{example}

\para{Numerical check.} The closed forms were compared with numerical integration of $\{G(t\mid x)-F(t\mid x)\}^2$. The comparison
used a normal and a lognormal clean distribution, shares of $10\%$ to $30\%$, and sizes of 3 to 20 standard deviations with
both signs and with one. The largest relative difference is \res{chk:worst:closed}\%, and a simulation of the two mean scores agrees
within \res{chk:worst:sim}\%. For gross errors in $2\%$ and $5\%$ of the rows, the central $90\%$ interval of the
contaminated distribution covers \res{chk:cover:2} and \res{chk:cover:5} of the clean outcomes by numerical inversion. The formula
gives \res{chk:coverf:2} and \res{chk:coverf:5}.

\para{The comparison with released models.} Fix a table, a model and a context size. Let $c_0$ be the mean score
of the model on clean contexts and $\delta$ the size of the errors, both in standard deviations of the outcome. The
limit is computed as $\varepsilon^2\{\E|D+\delta|-\tfrac14\E|D+2\delta|-\tfrac34\E|D|\}$, with the difference $D$ of
two clean outcomes taken normal with mean zero and $\E|D|=2c_0$. For errors of 8 and of 20 standard deviations this equals $\varepsilon^2(\delta/2-3c_0/2)$ to within
\res{rec:grossdev}\% on every table, so the assumption of a normal shape plays no part. For errors of 3 standard
deviations the shape of the clean distribution enters the limit. The observed excess is the mean score with errors minus
$c_0$. Table~\ref{app:tab:recorded} reports the ratio of the two, each averaged over the \res{ncommon} tables with at
least 4,000 rows. The score $c_0$ of a model with a finite context exceeds that of the true distribution. This makes the computed limit too
small, and the ratios too large, by an amount that shrinks as the context grows. Agreement of the scores is
necessary for convergence to the contaminated distribution but not sufficient: the regret on clean outcomes is
$\int(Q_k-F)^2$, so agreement constrains the distance of $Q_k$ from $F$, not from $G$.

\begin{table}[ht]
\caption{Excess error under contamination divided by the limit of Proposition~\ref{prop:recorded}, by context size.
Errors: share of context outcomes and size in standard deviations, random signs.}
\label{app:tab:recorded}
\vskip 0.1in
\centering\small
\begin{tabular}{llcccc}
\toprule
Model & Errors & 64 & 256 & 1,000 & 4,000\\
\midrule
TabPFN-3.5 & 10\% at 8 & 1.96 & 1.55 & 1.32 & 1.15\\
TabPFN-3.5 & 20\% at 8 & 1.95 & 1.31 & 1.13 & 1.02\\
TabPFN-3.5 & 20\% at 3 & 2.38 & 1.61 & 1.38 & 1.21\\
TabPFN-3.5 & 20\% at 20 & 2.12 & 1.37 & 1.29 & 1.24\\
\addlinespace
TabICLv2 & 10\% at 8 & 6.93 & 2.00 & 1.43 & 1.22\\
TabICLv2 & 20\% at 8 & 3.74 & 1.51 & 1.30 & 1.14\\
TabICLv2 & 20\% at 3 & 4.18 & 1.74 & 1.54 & 1.42\\
TabICLv2 & 20\% at 20 & 3.59 & 1.45 & 1.28 & 1.17\\
\addlinespace
TabPFN-3.5 trained & 10\% at 8 & 0.31 & 0.16 & 0.15 & 0.07\\
TabPFN-3.5 trained & 20\% at 8 & 0.24 & 0.07 & 0.08 & 0.04\\
TabPFN-3.5 trained & 20\% at 3 & 1.00 & 0.36 & 0.29 & 0.18\\
TabPFN-3.5 trained & 20\% at 20 & 0.14 & 0.03 & 0.04 & 0.03\\
\addlinespace
TabICLv2 trained & 10\% at 8 & 0.53 & 0.36 & 0.35 & 0.33\\
TabICLv2 trained & 20\% at 8 & 0.31 & 0.15 & 0.19 & 0.19\\
TabICLv2 trained & 20\% at 3 & 1.42 & 0.53 & 0.53 & 0.50\\
TabICLv2 trained & 20\% at 20 & 0.15 & 0.07 & 0.09 & 0.10\\
 
\bottomrule
\end{tabular}
\end{table}

\para{Distance to the contaminated distribution.} Agreement of the scores leaves open where $Q_k$ lies, so we
measured it on synthetic tables with a known clean distribution. The covariates are four independent standard normal
variables. The mean of the outcome is linear, additive or with an interaction, scaled to unit variance, and the noise
has unit variance and is normal or a standardized lognormal with parameter 0.6, which gives six tasks. A share
$\varepsilon$ of the context outcomes is moved by $+\delta$ or $-\delta$ with equal probabilities, with $\delta$ equal
to 8 standard deviations of the outcome. For each task, context size and $\varepsilon$ there are \res{conv:nrep}
contexts and \res{conv:nq} query points, each with \res{conv:m} draws from the model. At each query point
$\int(Q_k-G)^2$ and $\int(Q_k-F)^2$ are computed on a grid from the empirical distribution function of the draws,
less its bias $(2m)^{-1}\E|W-W'|$ estimated from the draws, and $\int(F-G)^2$ exactly. Table~\ref{app:tab:conv}
gives the means of the first two over query points, contexts and tasks, divided by the mean of the third. If $Q_k$
moved along the segment from $F$ to $G$, the two ratios would be $(1-t)^2$ and $t^2$ at its point $t$. The criteria,
fixed before the run, are in Appendix~\ref{app:sec:rules}.

\begin{table*}[ht]
\caption{Distance of the predictive distribution from the contaminated distribution $G$ and from the clean distribution
$F$, as shares of the distance between them, on synthetic tables with errors of 8 standard deviations in a share
$\varepsilon$ of the context outcomes, by context size.}
\label{app:tab:conv}
\vskip 0.1in
\centering\small
\begin{tabular}{llcccccccc}
\toprule
& & \multicolumn{4}{c}{$\int(Q_k-G)^2/\int(F-G)^2$} & \multicolumn{4}{c}{$\int(Q_k-F)^2/\int(F-G)^2$}\\
\cmidrule(lr){3-6}\cmidrule(lr){7-10}
Model & $\varepsilon$ & 64 & 256 & 1,000 & 4,000 & 64 & 256 & 1,000 & 4,000\\
\midrule
TabPFN-3.5 & $10\%$ & 2.757 & 0.637 & 0.186 & 0.095 & 4.025 & 1.704 & 1.246 & 1.189\\
TabPFN-3.5 & $20\%$ & 0.783 & 0.210 & 0.076 & 0.037 & 2.087 & 1.354 & 1.190 & 1.100\\
\addlinespace
TabICLv2 & $10\%$ & 6.756 & 1.624 & 0.523 & 0.276 & 8.854 & 2.859 & 1.418 & 1.020\\
TabICLv2 & $20\%$ & 2.295 & 0.592 & 0.266 & 0.188 & 3.977 & 1.865 & 1.284 & 1.132\\
\addlinespace
TabPFN-3.5 trained & $10\%$ & 2.905 & 1.382 & 1.100 & 1.024 & 2.561 & 0.472 & 0.124 & 0.071\\
TabPFN-3.5 trained & $20\%$ & 1.275 & 1.038 & 0.995 & 0.900 & 0.720 & 0.125 & 0.040 & 0.028\\
 
\bottomrule
\end{tabular}
\end{table*}

\section{Filters and the Complete Class}\label{app:sec:filter}

In the setting of Proposition~\ref{prop:filter}, fix $x$, write $F$ and $\widetilde{F}$ also for the distributions with
distribution functions $F(\cdot\mid x)$ and $\widetilde{F}(\cdot\mid x)$, and let $I=[\mu(x)-b,\mu(x)+b]$, so that
$p(x)=F(I)$ and $\widetilde{F}(A)=F(A\cap I)/p(x)$ for every Borel set $A$.

\begin{proof}[Proof of Proposition~\ref{prop:filter}]
For coverage, $F(A)=p(x)\,\widetilde{F}(A)$ for every $A\subseteq I$. The regret in continuous ranked probability
score of predicting $\widetilde{F}$ when the truth is $F$ is $\int\{\widetilde{F}(t)-F(t)\}^2\,dt$, and
$\widetilde{F}\ne F$ because $\widetilde{F}(I)=1>p(x)$. Finally, $F$ puts mass $1-p(x)$ where $\widetilde{F}$ has no
density, so the expected logarithmic score is infinite.
\end{proof}

Averaging the first statement over $x$ gives a prediction that can be checked without knowing $\mu$: on clean data the
coverage of a filtered predictor is the coverage without the filter times the share of rows that the filter keeps.
Table~\ref{app:tab:filter} tests it on the 13 tables for two filters in front of the second version of TabPFN
\citep{hollmann2025}. The runs come from an earlier stage of this work, in which the share of rows kept was
recorded. The
first drops rows whose outcome lies beyond $3.5$ robust standard deviations of the median. For this filter the
prediction is within \res{fchk:outcome:256:gap} of the observed mean coverage at both context sizes. Across
tables the loss of coverage follows the share of rows removed (correlations \res{fchk:outcome:64:corr} and
\res{fchk:outcome:256:corr}). At 256 rows the filter removed more than $5\%$ of the clean rows in
\res{fchk:outcome:256:nbig} tables, at most \res{fchk:outcome:256:maxdrop}\%, and under $1\%$ in
\res{fchk:outcome:256:nsmall} others. The second is a residual filter of the kind used in
Section~\ref{sec:experiments}. There the direction is right and the prediction overstates the loss
(\res{fchk:residual:256:pred} against \res{fchk:residual:256:obs} observed), because a predictor fitted to 256 rows
does not reproduce the truncated distribution exactly. For the residual filters in front of \tpfn{} the share of rows kept
was not recorded. Their coverage on clean contexts of 256 rows is \res{cov:256:TabPFN35_trim:clean},
\res{cov:256:TabPFN35_trim5:clean} and \res{cov:256:TabPFN35_trim8:clean} at the cutoffs $3.5$, $5$ and $8$, against
\res{cov:256:TabPFN35:clean} without a filter: it rises with the cutoff, as the proposition requires.

\begin{table}[ht]
\centering\small
\caption{Check of Proposition~\ref{prop:filter} on clean data, the second version of TabPFN behind two filters:
nominal 90\% intervals, means over 13 tables and 5 repetitions. Kept: share of rows the filter keeps. Error: mean
absolute difference between predicted and observed coverage over tables.}\label{app:tab:filter}
\vskip 0.1in
\begin{tabular}{lrrrrrr}
\toprule
Filter & Rows & Kept & No filter & Predicted & Observed & Error\\
\midrule
Outcome & 64 & 0.978 & 0.871 & 0.852 & 0.853 & 0.011\\
Outcome & 256 & 0.976 & 0.881 & 0.859 & 0.862 & 0.006\\
Residual & 256 & 0.956 & 0.881 & 0.842 & 0.860 & 0.023\\
 
\bottomrule
\end{tabular}
\end{table}

For a predictor $Q$, that is, any measurable map from $C$ to a predictive distribution, write
$r_0(Q)=\E\,\ES\{Q(\,\cdot\mid C),Y^*\}$ for the expectation over clean tasks and $r_1(Q)$ for the same expectation
over contaminated tasks.

\begin{proof}[Proof of Theorem~\ref{thm:class}]
Let $\phi_0(\rho)=r_0(q_\rho)$ and $\phi_1(\rho)=r_1(q_\rho)$. By Proposition~\ref{prop:target}, $q_\rho$ minimizes
$(1-\rho)r_0+\rho r_1$ over all predictors.

\emph{Monotonicity.} Take $\rho<\rho'$ and write $\Delta_j=\phi_j(\rho')-\phi_j(\rho)$. Optimality of $q_\rho$ at
weight $\rho$ and of $q_{\rho'}$ at weight $\rho'$ give $(1-\rho)\Delta_0+\rho\Delta_1\ge0$ and
$(1-\rho')\Delta_0+\rho'\Delta_1\le0$. Subtracting, $\Delta_0\ge\Delta_1$. If $\Delta_0<0$ then $\Delta_1<0$ and the
first inequality fails; if $\Delta_1>0$ then $\Delta_0>0$ and the second fails. Hence $\phi_0$ is nondecreasing and
$\phi_1$ is nonincreasing.

\emph{Continuity of $\phi_0$.} By Lemma~\ref{app:lem:mix} and the argument of Theorem~\ref{thm:price}, for every
$\rho\in[0,1]$,
\[
\phi_0(\rho)-\phi_0(0)=\tfrac12\,\E_{m_0}\Bigl[\Bigl\{\frac{\rho L}{(1-\rho)+\rho L}\Bigr\}^2\mathcal{D}^2(q_0,q_1)\Bigr],
\]
where $0<L<\infty$ almost surely by mutual absolute continuity. The integrand is continuous in $\rho$ on $[0,1]$ and
bounded by $\mathcal{D}^2(q_0,q_1)$, which is integrable, so $\phi_0$ is continuous on $[0,1]$ by dominated
convergence.

\emph{Domination.} Let $c=r_0(Q)$. Since $q_0$ minimizes $r_0$, $c\ge\phi_0(0)$. If $c\ge\phi_0(1)$, take
$\rho^*=1$: $r_0(q_1)\le c$, and $q_1$ minimizes $r_1$. Otherwise the intermediate value theorem gives
$\rho^*\in[0,1)$ with $\phi_0(\rho^*)=c$. If $\rho^*>0$, optimality of $q_{\rho^*}$ gives
$(1-\rho^*)c+\rho^*\phi_1(\rho^*)\le(1-\rho^*)c+\rho^*r_1(Q)$, that is, $\phi_1(\rho^*)\le r_1(Q)$. If $\rho^*=0$,
then $r_0(Q)=r_0(q_0)$, so $Q=q_0$ almost everywhere under $m_0$ by strict propriety of the energy score, hence
almost everywhere under $m_1$, and $r_1(Q)=r_1(q_0)$.
\end{proof}

\begin{corollary}[Filters]\label{app:cor:filter}
For every pipeline of a filter and a predictor there is a mixing weight $\rho^*$ such that the target trained under contamination
$q_{\rho^*}$ is at least as good on clean tasks and at least as good on contaminated tasks. Suppose in addition that the regret of the pipeline on clean data $r_0(Q)-r_0(q_0)$ stays above some $\eta>0$ for all context
sizes, as in Proposition~\ref{prop:filter}, that the contamination is detectable in the sense that $A_k\to0$, and
that $\mathcal{D}^2(q_0,q_1)$ is uniformly integrable over $k$ under $m_0$. Then for every fixed $\rho<1$ and all
large $k$ the target $q_\rho$ is strictly better than the pipeline on clean tasks.
\end{corollary}
\begin{proof}
The first statement is Theorem~\ref{thm:class}. For the second, Theorem~\ref{thm:price} bounds the clean data regret
of $q_\rho$ by
\[
\tfrac12\,\E_{m_0}\bigl\{\min(1,aL)\,\mathcal{D}^2(q_0,q_1)\bigr\}.
\]
Since $\E_{m_0}\sqrt{L}$ equals $A_k$ and
tends to zero, the ratio $L$ tends to zero in probability under $m_0$, and uniform integrability gives convergence of the bound to zero, while
the regret of the pipeline stays above $\eta$.
\end{proof}

\section{The Exact Tradeoff}\label{app:sec:tradeoff}

The results so far concern one family of predictors. This section concerns all of them. For a predictor $Q$, let
$\mathrm{Reg}_0(Q)=r_0(Q)-r_0(q_0)$ and $\mathrm{Reg}_1(Q)=r_1(Q)-r_1(q_1)$ be its regrets on clean and on
contaminated tasks, each measured against a predictor that is told which kind of task it faces. For the energy score,
$\mathrm{Reg}_0(Q)=\tfrac12\E_{m_0}\mathcal{D}^2(q_0,Q)$ and $\mathrm{Reg}_1(Q)=\tfrac12\E_{m_1}\mathcal{D}^2(q_1,Q)$.
In this section $q_\lambda$ and $m_\lambda$ denote the target and the density of $C$ when the mixing weight is
$\lambda$.

For $0<\lambda<1$ define
\[
T_\lambda=\frac12\int\frac{(1-\lambda)\,m_0(C)\;\lambda\,m_1(C)}{m_\lambda(C)}\;
\mathcal{D}^2\bigl\{q_0(\,\cdot\mid C),q_1(\,\cdot\mid C)\bigr\}\,dC ,
\]
the overlap between clean and contaminated contexts, weighted by how much the two informed predictions disagree.

\begin{theorem}[Exact tradeoff]\label{app:thm:tradeoff}
Assume that $q_0$ and $q_1$ have finite first moments for almost every $C$. For every predictor $Q$ with finite
risks:
\begin{enumerate}
\item[(a)] for every $\lambda\in(0,1)$,
\[
(1-\lambda)\,\mathrm{Reg}_0(Q)+\lambda\,\mathrm{Reg}_1(Q)=T_\lambda+\tfrac12\,\E_{m_\lambda}\mathcal{D}^2\bigl\{q_\lambda(\,\cdot\mid C),Q(\,\cdot\mid C)\bigr\},
\]
so the weighted regret is at least $T_\lambda$, with equality only for $Q=q_\lambda$;
\item[(b)] without weights,
\[
\sqrt{\mathrm{Reg}_0(Q)}+\sqrt{\mathrm{Reg}_1(Q)}\;\ge\;
\frac{\int\min\{m_0(C),m_1(C)\}\,\mathcal{D}\{q_0(\,\cdot\mid C),q_1(\,\cdot\mid C)\}\,dC}{\sqrt{2\{1-\TV(m_0,m_1)\}}},
\]
and in particular $\sqrt{\mathrm{Reg}_0(Q)}+\sqrt{\mathrm{Reg}_1(Q)}\ge\Delta\sqrt{\{1-\TV(m_0,m_1)\}/2}$ when
$\mathcal{D}(q_0,q_1)\ge\Delta$ for every context;
\item[(c)] for the logarithmic score, with $Z$ the indicator of a contaminated task and $\Prob(Z=1)=\lambda$,
\[
(1-\lambda)\,\mathrm{Reg}^{\log}_0(Q)+\lambda\,\mathrm{Reg}^{\log}_1(Q)=I_\lambda(Z;Y^*\mid C)+\E_{m_\lambda}\KL\bigl\{q_\lambda(\,\cdot\mid C)\,\big\|\,Q(\,\cdot\mid C)\bigr\},
\]
where $I_\lambda(Z;Y^*\mid C)\le-\lambda\log\lambda-(1-\lambda)\log(1-\lambda)$ is the conditional mutual information
between the contamination indicator and the query outcome given the context.
\end{enumerate}
\end{theorem}
\begin{proof}
(a) The form $B(\mu,\nu)=-\iint\|u-v\|\,d\mu(u)\,d\nu(v)$ is a nonnegative definite bilinear form on signed measures
of total mass zero with finite first moment, and $\mathcal{D}^2(P,Q)=B(P-Q,P-Q)$ \citep{szekely2013,sejdinovic2013}.
In any space with such a form and for weights $w_0,w_1>0$,
\[
w_0\|a-u\|^2+w_1\|b-u\|^2=\frac{w_0w_1}{w_0+w_1}\|a-b\|^2+(w_0+w_1)\Bigl\|u-\frac{w_0a+w_1b}{w_0+w_1}\Bigr\|^2 .
\]
Apply it for fixed $C$ with $w_0=(1-\lambda)m_0(C)$, $w_1=\lambda m_1(C)$, $a=q_0$, $b=q_1$, $u=Q$; by
Lemma~\ref{app:lem:mix} the weighted average is $q_\lambda$. Integrating over $C$ and halving gives the identity, and
$\mathcal{D}^2(q_\lambda,Q)=0$ only if the two distributions coincide.

(b) $\mathcal{D}$ satisfies the triangle inequality, so
$\mathcal{D}(q_0,q_1)\le\mathcal{D}(q_0,Q)+\mathcal{D}(Q,q_1)$. Integrate against $\nu=\min(m_0,m_1)$, whose total
mass is $1-\TV(m_0,m_1)$. By the inequality of Cauchy and Schwarz and $\nu\le m_0$,
$\int\nu\,\mathcal{D}(q_0,Q)\le\{1-\TV\}^{1/2}\{\E_{m_0}\mathcal{D}^2(q_0,Q)\}^{1/2}=\{2(1-\TV)\,\mathrm{Reg}_0(Q)\}^{1/2}$,
and likewise for $q_1$ with $\nu\le m_1$.

(c) The left side equals $\E_{m_\lambda}[\pi_0\KL(q_0\|Q)+(1-\pi_0)\KL(q_1\|Q)]$. The compensation identity for
mixtures gives
\[
\pi_0\KL(q_0\|Q)+(1-\pi_0)\KL(q_1\|Q)=\pi_0\KL(q_0\|q_\lambda)+(1-\pi_0)\KL(q_1\|q_\lambda)+\KL(q_\lambda\|Q),
\]
and the expectation of the first two terms is $I_\lambda(Z;Y^*\mid C)$ by definition. Finally,
$I_\lambda(Z;Y^*\mid C)$ is at most the entropy of $Z$.
\end{proof}

Part (a) settles what can be hoped for. A filter, an M estimator, a minimum divergence estimator, a neural network:
each is some $Q$, and none can bring the weighted regret below $T_\lambda$. Training under contamination attains
$T_\lambda$ exactly. Robustness is therefore free for a class of errors precisely when $T_\lambda$ is negligible, that
is, when contexts with such errors can be told from clean ones or the errors would not change the prediction. When
neither holds, the loss is not a defect of any method. Part (b) states this as an uncertainty relation between the
two regrets, and part (c) gives the same quantity for the logarithmic score as the information about the query
outcome carried by knowing whether the context is contaminated.

In the normal location model of Table~\ref{app:tab:sim}, numerical evaluation gives $T_\lambda$ between $0.0002$ and
$0.0003$ for gross errors at $k=8$ and $0.00003$ at $k=32$, against a clean score near $0.6$, and between $0.16$ and
$0.44$ for the undetectable shift. In the shift case the bound in (b) is $1.31$ and the predictors on the frontier
attain $1.35$, so the relation is close to sharp where it matters.

\iflocal
\section{The Local Regime}\label{app:sec:local}

The results of Section~\ref{sec:theory} separate errors that a context reveals from errors that it cannot reveal.
Realistic cases lie between. With 256 rows and $5\%$ of them wrong there are thirteen bad rows, a number of the order
$\sqrt{k}$. This appendix lets the contamination rate be $r/\sqrt{k}$ with $r$ fixed, the scaling of
\citet{rieder1994} and \citet{bickel1984}, under which the bias caused by the errors has the order $k^{-1/2}$ of the
sampling error. The clean model is parametric here, so the results describe the estimation of a regression function
of fixed dimension, and they indicate what to expect of richer models.

\para{Setting.} The clean model $\{P_\theta:\theta\in\Theta\subset\R^d\}$ is differentiable in quadratic mean at
$\theta_0$, with score $\dot\ell$, nonsingular Fisher information $\mathcal{I}$ and efficient influence function
$\psi_{\mathrm{eff}}=\mathcal{I}^{-1}\dot\ell$; expectations without subscript are under $P_{\theta_0}$. The
contaminating distribution $H_\theta\ll P_\theta$ may depend on the parameter, as when an error is a shift by a multiple of
the scale, and $h_\theta=dH_\theta/dP_\theta-1$, with $h=h_{\theta_0}\in L^2(P_{\theta_0})$. For local parameters
$(t,r)\in\R^d\times[0,\infty)$, $P^{(k)}_{t,r}$ is the distribution of $k$ independent observations $O_1,\dots,O_k$ from
$(1-r/\sqrt{k})\,P_\theta+(r/\sqrt{k})\,H_\theta$ at $\theta=\theta_0+t/\sqrt{k}$, so that $r=0$ is a clean task. Two
constants summarize the contamination:
\[
\beta=\int\psi_{\mathrm{eff}}\,dH_{\theta_0}=\mathcal{I}^{-1}\E(\dot\ell\,h),\qquad
\kappa^2=\E\{(h^\perp)^2\},\qquad h^\perp=h-\E(h\,\dot\ell^{\top})\,\mathcal{I}^{-1}\dot\ell ,
\]
and $U_k=k^{-1/2}\sum_i\psi_{\mathrm{eff}}(O_i)$, $W_k=k^{-1/2}\sum_ih^\perp(O_i)/\kappa$ when $\kappa>0$. The vector
$\beta$ is the bias of the efficient estimator for each unit of $r$, the consequence of the contamination. The number
$\kappa$ measures the part of the contamination that the parameters of the model cannot imitate, its detectability.

\para{Assumption L.} The log likelihood ratio of $P^{(k)}_{t,r}$ to $P^{(k)}_{0,0}$ equals
$t^{\top}\Delta_k+r\Gamma_k-\tfrac12(t,r)J(t,r)^{\top}+o_P(1)$ under $P^{(k)}_{0,0}$, with
$\Delta_k=k^{-1/2}\sum_i\dot\ell(O_i)$, $\Gamma_k=k^{-1/2}\sum_ih(O_i)$ and $J$ the covariance matrix of
$(\dot\ell,h)$. This is local asymptotic normality of the contaminated family. When $H$ does not depend on $\theta$
it follows from differentiability in quadratic mean of the path $s\mapsto(1-sr)P_{\theta_0+st}+srH$
\citep[Theorem~7.2]{vandervaart1998}.

\begin{lemma}[Limit experiment]\label{app:lem:limit}
Under Assumption~L with $\kappa>0$, under $P^{(k)}_{t,r}$ the pair $(U_k,W_k)$ converges in distribution to $(U,W)$
with $U\sim N_d(t+\beta r,\mathcal{I}^{-1})$ and $W\sim N(\kappa r,1)$ independent, and the experiments
$\{P^{(k)}_{t,r}\}$ converge to the experiment of observing $(U,W)$.
\end{lemma}
\begin{proof}
Under $P^{(k)}_{0,0}$ the vector $(U_k,W_k,\Delta_k,\Gamma_k)$ is asymptotically normal with
$\mathrm{Cov}(U_k,\Delta_k)=I_d$, $\mathrm{Cov}(U_k,\Gamma_k)=\E(\psi_{\mathrm{eff}}h)=\beta$,
$\mathrm{Cov}(W_k,\Delta_k)=0$ and $\mathrm{Cov}(W_k,\Gamma_k)=\E(h^\perp h)/\kappa=\kappa$. Le Cam's third lemma gives
the shifted means $t+\beta r$ and $\kappa r$. The map $(\Delta,\Gamma)\mapsto(U,W)$ is linear and invertible, so
$(U,W)$ is sufficient in the Gaussian limit.
\end{proof}

\begin{theorem}[Exchange rate for linear estimators]\label{app:thm:exchange}
Let Assumption~L hold with $\kappa>0$, let $\hat\theta$ be regular and asymptotically linear with influence function
$\psi$, and let $b_\psi=\int\psi\,dH_{\theta_0}$. Then $\sqrt{k}(\hat\theta-\theta_0)-t$ converges in distribution to
$N(r\,b_\psi,\mathrm{Cov}\,\psi)$ under $P^{(k)}_{t,r}$, and
\[
\mathrm{Cov}(\psi)\;\succeq\;\mathcal{I}^{-1}+\frac{(\beta-b_\psi)(\beta-b_\psi)^{\top}}{\kappa^2}.
\]
If $\kappa=0$, then $b_\psi=\beta$ for every such estimator.
\end{theorem}
\begin{proof}
The limit distribution follows from Le Cam's third lemma, since $\mathrm{Cov}(\psi,\dot\ell)=I_d$ and
$\mathrm{Cov}(\psi,h)=\E(\psi h)=b_\psi$. Write $\psi=\psi_{\mathrm{eff}}+\chi$. Then $\E(\chi\,\dot\ell^{\top})=0$, so
$\mathrm{Cov}(\psi)=\mathcal{I}^{-1}+\mathrm{Cov}(\chi)$ and
$b_\psi-\beta=\E(\chi h)=\E(\chi h^\perp)$. By the inequality of Cauchy and Schwarz in matrix form,
\[
\mathrm{Cov}(\chi)\;\succeq\;\frac{\E(\chi h^\perp)\,\E(\chi h^\perp)^{\top}}{\E\{(h^\perp)^2\}},
\]
with equality if and only if $\chi$ is a multiple of $h^\perp$. If $\kappa=0$ then $h^\perp=0$ and
$\E(\chi h)=0$.
The inequality is an equality if and only if $\psi=\psi_{\mathrm{eff}}-(\beta-b_\psi)h^\perp/\kappa^2$.
\end{proof}

M estimators, trimmed means, a filter with a fixed cutoff followed by a regular estimator, and minimum divergence
estimators are all asymptotically linear. Each buys a reduction of the bias from $\beta$ to $b_\psi$ with variance on
clean data at the fixed rate $1/\kappa^2$.

In a semiparametric clean model with tangent space $\mathcal{T}$ the same proof applies to a scalar functional. There
$\beta=\E(\psi_{\mathrm{eff}}h)$ and $\kappa^2$ is the squared norm of the part of $h$ orthogonal to $\mathcal{T}$, so
contamination can be corrected exactly to the extent that it is not a tangent of the clean model. For a fully
nonparametric clean model $\kappa=0$: every contaminated distribution is then a possible clean distribution, the situation of
Proposition~\ref{prop:recorded}. That the worst case
bias depends on the component of the influence function along the directions of misspecification, and the variance
on all of it, is the starting point of \citet{bonhomme2022}.

\begin{theorem}[Limit of the target trained under contamination]\label{app:thm:limit}
In the limit experiment of Lemma~\ref{app:lem:limit}, let the loss be $(\hat t-t)^{\top}M(\hat t-t)$ with $M$ nonnegative
definite and $\|x\|_M^2=x^{\top}Mx$, let $r=0$ with probability $1-\lambda$ and $r\sim G$ with probability $\lambda$,
where $\int r^2dG<\infty$, and consider estimators that are equivariant in $t$, that is,
$\hat t(U+u,W)=\hat t(U,W)+u$.
\begin{enumerate}
\item[(a)] Every equivariant estimator has the form $\hat t=U-g(W)$, and its risk at $(t,r)$ is
$\mathrm{tr}(M\mathcal{I}^{-1})+\E_r\|\beta r-g(W)\|_M^2$.
\item[(b)] The Bayes equivariant estimator is $\hat t_\lambda=U-\beta\,a_\lambda(W)$ with
\begin{align*}
a_\lambda(w)&=\E_\lambda(r\mid W=w)=\{1-\pi_0^\lambda(w)\}\,a_1(w),\\
\pi_0^\lambda(w)&=\frac{(1-\lambda)\,\varphi(w)}{(1-\lambda)\,\varphi(w)+\lambda\int\varphi(w-\kappa r)\,dG(r)},
\end{align*}
where $a_1(w)=\E_G(r\mid W=w)$ and $\varphi$ is the standard normal density.
\item[(c)] Its risk exceeds the efficient risk $\mathrm{tr}(M\mathcal{I}^{-1})$ by
$\|\beta\|_M^2\,\E_0\{a_\lambda(W)^2\}$ on clean tasks and by $\|\beta\|_M^2\,\E\{a_\lambda(W)-r\}^2$ on contaminated
tasks. The achievable pairs of risks are $\mathrm{tr}(M\mathcal{I}^{-1})$ plus $\|\beta\|_M^2$ times the risk set of
estimating $r\ge0$ from one observation $W\sim N(\kappa r,1)$, with $r=0$ against $r\sim G$.
\item[(d)] An asymptotically linear estimator with influence function $\psi$ has limit
$U-(\beta-b_\psi)W/\kappa$ plus independent noise: its correction is linear in $W$.
\end{enumerate}
\end{theorem}
\begin{proof}
(a) Taking $u=-U$ gives $\hat t(U,W)=U+\hat t(0,W)$. Since $U$ and $W$ are independent and $\E(U)=t+\beta r$, the
cross term vanishes. (b) and (c) By (a) the problem is to minimize $\E\|\beta r-g(W)\|_M^2$ under the prior, which
gives $g(W)=\beta\,\E(r\mid W)$; the form of $a_\lambda$ is Bayes' rule, as in Lemma~\ref{app:lem:mix}. (d) With
$S_k=k^{-1/2}\sum_i\psi(O_i)$, the covariances in the proof of Theorem~\ref{app:thm:exchange} give
$\E(S\mid U,W)=U+\mathrm{Cov}(S,W)\,W=U-(\beta-b_\psi)W/\kappa$ in the limit, and $S-\E(S\mid U,W)$ is independent of
$(U,W)$.
\end{proof}

In the local regime every contamination family thus acts through two numbers, and the problem reduces to one
dimension. A single normal statistic $W$, a goodness of fit statistic orthogonal to the model, has to tell how much
contamination there is, and the corresponding bias is then subtracted. The classical robust estimators answer with a linear
function of $W$. The target of training under contamination answers with the posterior mean under a prior that has
a point mass at zero. Its price on clean data, as a fraction of the efficient estimation risk, is
\[
\frac{\|\beta\|_M^2}{\mathrm{tr}(M\mathcal{I}^{-1})}\;\E_0\bigl[\{1-\pi_0^\lambda(W)\}^2a_1(W)^2\bigr],
\]
doubt squared times consequence squared, the local form of Theorem~\ref{thm:price}. Estimators of this kind go back
to the limited translation and pretest estimators discussed by \citet{bickel1984} and the compromise estimators of
\citet{hjort1994}. What the theorem adds is that training under contamination produces one of them, with an
explicit price.

\begin{corollary}[When nonlinearity pays]\label{app:cor:nonlinear}
Let $G$ be a point mass at $r_0$ and $s=\kappa r_0$. For the part of the weighted risk due to contamination, the best
affine correction attains $\|\beta\|_M^2\,\lambda(1-\lambda)\,r_0^2/\{1+\lambda(1-\lambda)s^2\}$ and the Bayes rule
attains at most $\tfrac12\|\beta\|_M^2\,r_0^2\sqrt{\lambda(1-\lambda)}\,e^{-s^2/8}$. Their ratio is at least
$2\sqrt{\lambda(1-\lambda)}\,e^{s^2/8}/\{1+\lambda(1-\lambda)s^2\}$, which is unbounded in $s$. If instead no prior is
placed on $r$ and the worst case over $0\le r\le r_{\max}$ is taken, affine corrections are within a factor $1.25$
of the minimax risk for the bias part \citep{donoho1990}.
\end{corollary}
\begin{proof}
For $a(w)=\alpha w/\kappa+\gamma$ the weighted risk is
$\alpha^2/\kappa^2+(1-\lambda)\gamma^2+\lambda\{(\alpha-1)r_0+\gamma\}^2$; minimizing over $\gamma$ and then $\alpha$
gives the first expression. For the Bayes rule, with $p$ the posterior probability of $r=r_0$, the posterior expected
loss is $r_0^2\,p(1-p)\le\tfrac12r_0^2\sqrt{p(1-p)}$, and
$\E\sqrt{p(1-p)}=\sqrt{\lambda(1-\lambda)}\int\sqrt{\varphi(w)\varphi(w-s)}\,dw=\sqrt{\lambda(1-\lambda)}\,e^{-s^2/8}$.
The last statement is the bound of \citet{donoho1990} for a normal mean restricted to an interval.
\end{proof}

The advantage of the Bayes rule comes from the point mass of the prior at $r=0$. It leaves contexts that look clean
nearly untouched and corrects those that look contaminated almost fully, whereas an affine correction must shrink
every context by the same factor. Without that knowledge, in the minimax formulation, the advantage is at most a factor
$1.25$.

\begin{example}[Shifted outcomes in a normal location model]\label{app:ex:local}
Let $P_\theta=N(\theta,1)$ and $H_\theta=N(\theta+\delta,1)$, a shift of the outcome by $\delta$ standard deviations. Then $h(z)=e^{\delta z-\delta^2/2}-1$ with $z=y-\theta_0$,
$\beta=\delta$ and $\kappa^2=e^{\delta^2}-1-\delta^2$. If the scale is also unknown, $\kappa^2$ decreases by
$\delta^4/2$. For small shifts $\kappa^2\approx\delta^4/2$ with known scale and $\delta^6/6$ with unknown scale: a
small shift is nearly a tangent of the model, hard to detect and still consequential. Assumption~B(iii) below holds with $B^2=e^{\delta^2}-1$. Table~\ref{app:tab:local} gives the
limits and a finite sample check for $r_0=1.6$, which is a $10\%$ error rate at $k=256$, and $\lambda=0.4$. The
simulated risks of the exact posterior mean approach the limit of Theorem~\ref{app:thm:limit}, quickly for
$\delta=1$ and slowly for $\delta=1.5$, where $h$ is heavy tailed. For $\delta=0.5$ the signal is $\kappa r_0=0.30$,
the limit risks are $1.10$ and $1.22$ against $1.00$ and $1.64$ for the mean, and the best affine rule does as well
as the Bayes rule.
\end{example}

\begin{table}[ht]
\centering\small
\caption{Local regime, normal location model: $k$ times the mean squared error on clean and on contaminated tasks,
written clean / contaminated; $r_0=1.6$, $\lambda=0.4$, 4000 replications. The lower bound on the clean variance from
Theorem~\ref{app:thm:exchange} is $1.011$, $1.027$ and $1.001$ for the Huber estimator, the median and the filter at
$\delta=1.5$.}\label{app:tab:local}
\vskip 0.1in
\begin{tabular}{lccc}
\toprule
 & Limit & $k=256$ & $k=1024$\\
\midrule
\multicolumn{4}{l}{$\delta=1$, signal $\kappa r_0=1.36$}\\
Mean & 1.00 / 3.56 & 1.00 / 3.67 & 1.01 / 3.47\\
Huber estimator & 1.05 / 3.21 & 1.05 / 3.41 & 1.05 / 3.16\\
Median & 1.57 / 3.45 & 1.57 / 3.69 & 1.59 / 3.44\\
Filter at 3.5 SD, then mean & 1.01 / 3.48 & 1.00 / 3.60 & 1.02 / 3.39\\
Trained under contamination & 1.31 / 1.58 & 1.34 / 1.75 & 1.32 / 1.60\\
\midrule
\multicolumn{4}{l}{$\delta=1.5$, signal $\kappa r_0=4.0$}\\
Mean & 1.00 / 6.76 & 0.98 / 7.01 & 0.98 / 6.89\\
Huber estimator & 1.05 / 5.00 & 1.04 / 5.63 & 1.03 / 5.30\\
Median & 1.57 / 4.59 & 1.57 / 5.31 & 1.54 / 4.92\\
Filter at 3.5 SD, then mean & 1.01 / 6.18 & 0.98 / 6.57 & 0.98 / 6.39\\
Trained under contamination & 1.08 / 1.13 & 1.29 / 1.84 & 1.21 / 1.58\\
\bottomrule
\end{tabular}
\end{table}

\begin{figure}[ht]
\centering
\includegraphics[width=0.42\textwidth]{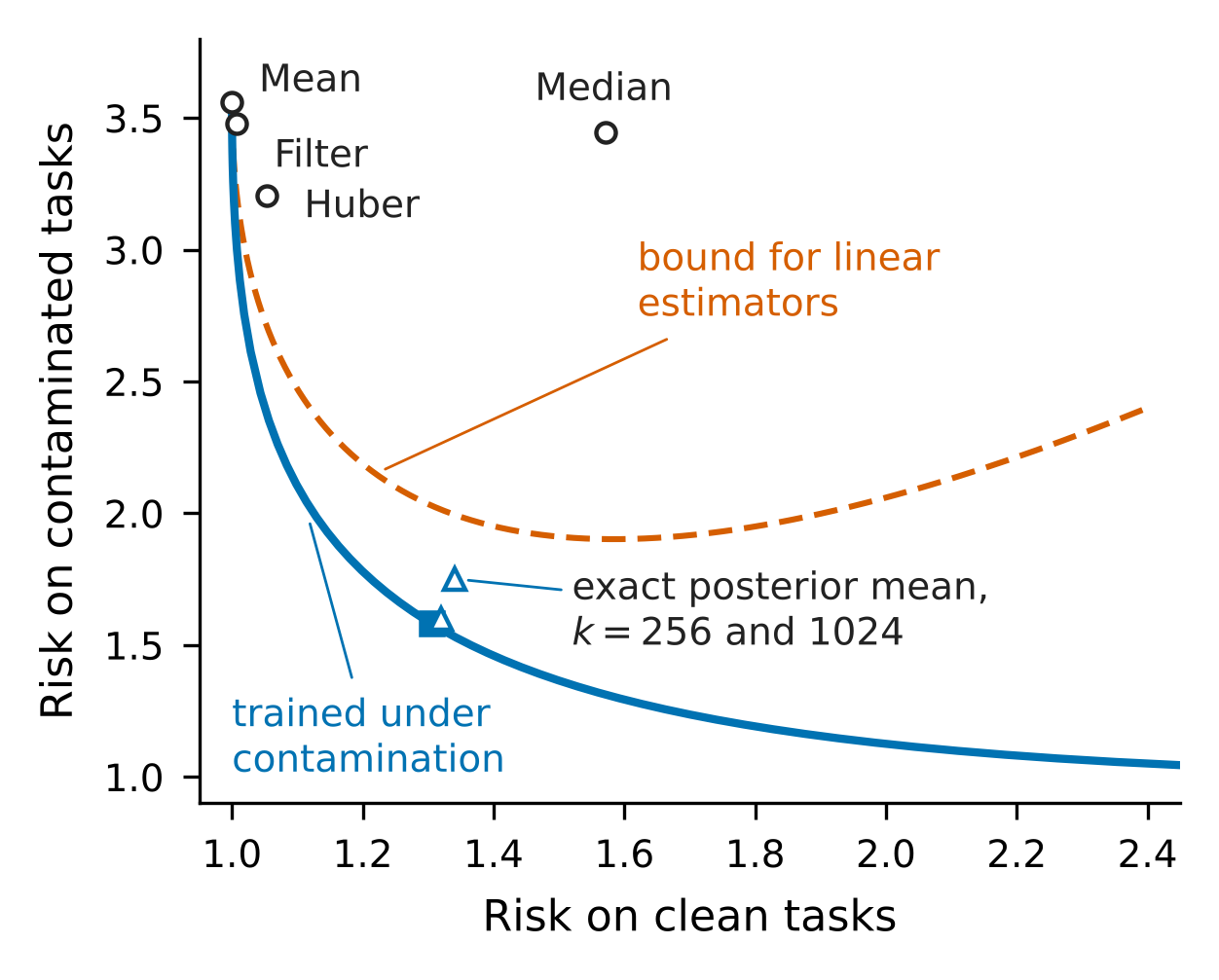}
\caption{Risks on clean and on contaminated tasks in the local regime, in units of the efficient variance, for a
normal location model with errors of one standard deviation and $r_0=1.6$. Dashed: lower bound for asymptotically
linear estimators (Theorem~\ref{app:thm:exchange}). Solid: the Bayes rules of Theorem~\ref{app:thm:limit} as
$\lambda$ varies; the square is $\lambda=0.4$ and the triangles are the exact posterior mean in simulation.}
\label{app:fig:frontier}
\end{figure}

Figure~\ref{app:fig:frontier} shows the two frontiers for $\delta=1$. The mean, the median, a Huber estimator and a
filter at $3.5$ standard deviations all lie on or above the linear bound. The Bayes rule lies below it, and the exact
posterior mean computed for contexts of 256 and 1024 rows approaches the limit.

Three things in Table~\ref{app:tab:local} matter. For shifts of one to one and a half standard deviations the
classical estimators and the filter remove little of the damage. The bias they leave, $b_\psi/\beta$, is $0.83$ for
the Huber estimator, $0.72$ for the median and $0.95$ for the filter at $\delta=1.5$. The target of training under
contamination removes most of it. Next, the price of that on clean data is not zero at first order: it is $8\%$ of
the estimation variance in the limit at the stronger signal and $31\%$ at the weaker one. Measured against the whole
predictive risk, which at these context sizes is dominated by the noise in the outcome, such a price is a fraction
of a percent. Finally, everything depends on $\kappa$, and $\kappa$ depends on what is known about clean data. For an
outcome with an unrestricted clean distribution it is zero and nobody gains. When covariates explain part of the outcome, the
relevant shift is $\delta/\tau$, with $\tau$ the conditional standard deviation, and $\kappa$ grows like
$e^{\delta^2/(2\tau^2)}$: the better an outcome is predicted, the easier an error in it is to see. Errors with random
signs have
$\beta=0$ for location parameters and act only through the scale.

Theorem~\ref{app:thm:limit} is a statement about the limit experiment. The next theorem shows that it describes
sequences of estimators: its risks are a lower bound, and the exact posterior mean under the contamination prior
attains them. The prior draws $\theta$ from a density $\pi$ and, independently, $r$ from
$\nu=(1-\lambda)\delta_0+\lambda G$; a task with context size $k$ has contamination rate $r/\sqrt{k}$.

\para{Assumption B.}
\begin{enumerate}
\item[(i)] $\pi$ is bounded, continuous and positive at the interior point $\theta_0$, and
$\int\|\theta\|\,\pi(\theta)\,d\theta<\infty$.
\item[(ii)] For every $\epsilon>0$ there are tests $\phi_k$ with $P^k_{\theta_0}\phi_k\to0$ and
$\sup\{P^k_\theta(1-\phi_k):\|\theta-\theta_0\|\ge\epsilon\}\to0$.
\item[(iii)] $\sup_{\theta\in\Theta}\int h_\theta^2\,dP_\theta\le B^2<\infty$.
\item[(iv)] $G$ is supported on $[0,\bar r]$.
\end{enumerate}

Conditions (i) and (ii) are those of the theorem of Bernstein and von Mises for the clean model
\citep[Theorem~10.1]{vandervaart1998}. Condition (iii) says that the contaminating distribution has a square integrable
density ratio to the clean distribution, uniformly over the model.

\begin{theorem}[The limit is a bound, and the posterior mean attains it]\label{app:thm:attain}
Let Assumption~L hold with $\kappa>0$ and let $G$ have bounded support. For $\lambda'\in[0,1]$ write
$b_{\lambda'}=\E\{\mathrm{Var}(r\mid W)\}$ for the Bayes risk of estimating $r$ from $W\sim N(\kappa r,1)$ under the
prior $(1-\lambda')\delta_0+\lambda'G$.
\begin{enumerate}
\item[(a)] \emph{Lower bound.} Let $T_k$ be estimators such that, under every $P^{(k)}_{t,r}$,
$\sqrt{k}(T_k-\theta_0)-t$ converges in distribution to some $L_r$ that does not depend on $t$. Let
$\varrho_0=\int\|x\|_M^2\,dL_0(x)$ and $\varrho_1=\iint\|x\|_M^2\,dL_r(x)\,dG(r)$. Then for every $\lambda'\in[0,1]$
\[
(1-\lambda')\,\varrho_0+\lambda'\varrho_1\;\ge\;\mathrm{tr}(M\mathcal{I}^{-1})+\|\beta\|_M^2\,b_{\lambda'},
\]
and $\liminf_k\E_{t,r}\|\sqrt{k}(T_k-\theta_0)-t\|_M^2\ge\int\|x\|_M^2\,dL_r(x)$ for every $(t,r)$. The pair of
limiting risks of $T_k$ on clean and on contaminated tasks therefore lies in the convex set bounded below by the
risks of the Bayes rules $\hat t_{\lambda'}$ of Theorem~\ref{app:thm:limit}, $0\le\lambda'\le1$.
\item[(b)] \emph{Attainment.} Under Assumption~B the posterior mean $\hat\theta_k=\E(\theta\mid O_1,\dots,O_k)$
under the contamination prior satisfies, under $P^{(k)}_{t,r}$ for every $(t,r)$,
\[
\sqrt{k}\,(\hat\theta_k-\theta_0)=U_k-\beta\,a_\lambda(W_k)+o_P(1).
\]
Hence $\sqrt{k}(\hat\theta_k-\theta_0)-t\rightsquigarrow U-t-\beta\,a_\lambda(W)$, a distribution that does not depend on $t$,
whose risks are those of Theorem~\ref{app:thm:limit}(c), and equality holds in (a) at $\lambda'=\lambda$.
\item[(c)] \emph{Prediction.} Let $\mu(\theta)=\int g\,dP_\theta$ be differentiable at $\theta_0$ with gradient
$\dot\mu$, and let $|\mu(\theta)-\mu(\theta_0)|\le c\,\|\theta-\theta_0\|$ on $\Theta$. Under Assumption~B the mean of
$g$ under the predictive distribution trained under contamination, $\hat\mu_k=\int\mu(\theta)\,\pi(\theta\mid O_1,\dots,O_k)\,d\theta$,
satisfies $\sqrt{k}\,\{\hat\mu_k-\mu(\theta_0)\}=\dot\mu^{\top}\{U_k-\beta\,a_\lambda(W_k)\}+o_P(1)$.
\end{enumerate}
\end{theorem}
\begin{proof}
(a) Under $P^{(k)}_{t,r}$ the statistic $\sqrt{k}(T_k-\theta_0)$ converges in distribution to $L_r$ shifted by
$t$. By Lemma~\ref{app:lem:limit} the experiments converge to a dominated Gaussian experiment, so by the
asymptotic representation theorem \citep[Theorem~9.3]{vandervaart1998} there is a randomized statistic
$T=T(U,W,V)$ in the limit experiment, with $V$ uniform on $[0,1]$ and independent of $(U,W)$, such that $T-t$ has
distribution $L_r$ under every $(t,r)$. Fix $\lambda'$ and $\tau>0$, and let $t\sim N_d(0,\tau^2I_d)$ and
$r\sim(1-\lambda')\delta_0+\lambda'G$ be independent. The risk of $T$ does not depend on $t$, so the left side of
the display equals $\E\|T-t\|_M^2$ under this prior and is at least the Bayes risk $B_\tau$. Given $(U,W,r)$,
$t\sim N_d\{A_\tau(U-\beta r),\Sigma_\tau\}$ with $\Sigma_\tau=(\mathcal{I}+\tau^{-2}I_d)^{-1}$ and
$A_\tau=\Sigma_\tau\mathcal{I}$, so
\[
B_\tau=\mathrm{tr}(M\Sigma_\tau)+\|A_\tau\beta\|_M^2\;\E\{\mathrm{Var}(r\mid U,W)\}.
\]
Given $r$, $U\sim N_d(\beta r,\mathcal{I}^{-1}+\tau^2I_d)$ independently of $W$, so that $(U,W)$ is as informative
about $r$ as one observation from $N(\sigma_\tau r,1)$ with
$\sigma_\tau^2=\kappa^2+\beta^{\top}(\mathcal{I}^{-1}+\tau^2I_d)^{-1}\beta\to\kappa^2$ as $\tau\to\infty$. For
$r\le\bar r$ the distributions $N(\sigma r,1)$ are continuous in $\sigma$ in total variation, uniformly in $r$, and an
estimator with values in $[0,\bar r]$ has bounded loss, so the Bayes risk of estimating $r$ is continuous in
$\sigma$. Hence $B_\tau\to\mathrm{tr}(M\mathcal{I}^{-1})+\|\beta\|_M^2\,b_{\lambda'}$. The statement about
$\liminf_k$ is the portmanteau lemma for the nonnegative continuous function $\|\cdot\|_M^2$.

(b) By Assumption~L and Le~Cam's first lemma, $P^{(k)}_{t,r}$ and $P_0=P^{(k)}_{0,0}$ are mutually contiguous, so it
is enough to prove the expansion under $P_0$; the limit distribution then follows from Lemma~\ref{app:lem:limit} and the
continuity of $a_\lambda$. Put $s=\sqrt{k}(\theta-\theta_0)$, $\pi_k(s)=\pi(\theta_0+s/\sqrt{k})$, and let
$\Lambda_k(s,r)$ be the density of the part of $P^{(k)}_{s,r}$ that is absolutely continuous with respect to $P_0$.
Then
\[
\sqrt{k}\,(\hat\theta_k-\theta_0)=\frac{\mathcal{N}_k}{\mathcal{D}_k},\qquad
(\mathcal{D}_k,\mathcal{N}_k)=\iint(1,s)\,\Lambda_k(s,r)\,\pi_k(s)\,ds\,d\nu(r).
\]
Let $Q_k(s,r)=s^{\top}\Delta_k+r\Gamma_k-\tfrac12(s,r)J(s,r)^{\top}$ be the quadratic of Assumption~L.

\emph{Step 1: compact sets.} Fix constants $N$ and $C$, and let $E_C=\{\|\Delta_k\|\le C,\ |\Gamma_k|\le C\}$. For fixed $(s,r)$,
$\Lambda_k(s,r)-e^{Q_k(s,r)}\to0$ in probability by Assumption~L. Moreover $\Lambda_k(s,r)$ converges in distribution
to a lognormal variable with mean one, and $\E_0\Lambda_k(s,r)\to1$ by contiguity, so $\Lambda_k(s,r)$ is uniformly
integrable; and $e^{Q_k}\le e^{(N+\bar r)C}$ on $E_C$ for $\|s\|\le N$, $r\le\bar r$. Hence
$g_k(s,r)=\E_0\{1_{E_C}|\Lambda_k(s,r)-e^{Q_k(s,r)}|\}\to0$ for every $(s,r)$, with $g_k\le1+e^{(N+\bar r)C}$. Since
$\pi$ is bounded and $\pi_k(s)\to\pi(\theta_0)$, Fubini's theorem and dominated convergence give
\[
\E_0\Bigl\{1_{E_C}\int_{\|s\|\le N}\!\int(1+\|s\|)\,\bigl|\Lambda_k\pi_k-\pi(\theta_0)e^{Q_k}\bigr|\,ds\,d\nu(r)\Bigr\}\;\to\;0 .
\]
As $P_0(E_C)$ is arbitrarily close to one for large $C$, the integral inside converges to zero in probability, for
every $N$ and therefore also for some sequence $N_k\to\infty$.

\emph{Step 2: tails.} Let $N_k\to\infty$. By differentiability in quadratic mean, with $\mathcal{I}$ nonsingular, and B(ii), there are tests $\phi_k$ and a constant
$c_0>0$ with $P_0\phi_k\to0$ and $P^k_\theta(1-\phi_k)\le\exp\{-c_0k(\|\theta-\theta_0\|^2\wedge1)\}$ for
$\|\theta-\theta_0\|\ge N_k/\sqrt{k}$ \citep[Lemma~10.3]{vandervaart1998}. The contaminated density is the clean
density times $\prod_i\{1+\varepsilon h_\theta(O_i)\}$ with $\varepsilon=r/\sqrt{k}$, and
$\E_\theta\{1+\varepsilon h_\theta\}^2\le1+\varepsilon^2B^2$ by B(iii). By the inequality of Cauchy and Schwarz, at
$\theta=\theta_0+s/\sqrt{k}$,
\[
\E_0\{(1-\phi_k)\Lambda_k(s,r)\}\;\le\;P^{(k)}_{s,r}(1-\phi_k)\;\le\;\{P^k_\theta(1-\phi_k)\}^{1/2}\,(1+r^2B^2/k)^{k/2}
\;\le\;e^{\bar r^2B^2/2}\,e^{-c_0(\|s\|^2\wedge k)/2}.
\]
Therefore
\begin{multline*}
\E_0\Bigl\{(1-\phi_k)\int_{\|s\|>N_k}\!\int(1+\|s\|)\,\Lambda_k\pi_k\,ds\,d\nu(r)\Bigr\}\\
\le e^{\bar r^2B^2/2}\Bigl\{\sup\pi\int_{\|s\|>N_k}(1+\|s\|)\,e^{-c_0\|s\|^2/2}\,ds+e^{-c_0k/2}\int(1+\|s\|)\,\pi_k(s)\,ds\Bigr\},
\end{multline*}
and the last integral is of order $k^{(d+1)/2}$ by B(i). Both terms tend to zero, so the tail integral tends to
zero in probability, because $\phi_k\to0$ in probability.

\emph{Step 3: the Gaussian integral.} On $E_C$ the integral of $(1+\|s\|)e^{Q_k}$ over $\|s\|>N_k$ also tends to
zero. Steps 1 and 2 therefore give
$(\mathcal{D}_k,\mathcal{N}_k)=\pi(\theta_0)\iint(1,s)\,e^{Q_k(s,r)}\,ds\,d\nu(r)+o_P(1)$. With
$U_k=\mathcal{I}^{-1}\Delta_k$ and $\E(\dot\ell\,h)=\mathcal{I}\beta$, completing the square gives
\[
Q_k(s,r)=-\tfrac12(s-U_k+\beta r)^{\top}\mathcal{I}\,(s-U_k+\beta r)+\tfrac12U_k^{\top}\mathcal{I}U_k
+r\,\kappa W_k-\tfrac12r^2\kappa^2,
\]
because $\Gamma_k-\beta^{\top}\Delta_k=\kappa W_k$ and $\E h^2-\beta^{\top}\mathcal{I}\beta=\kappa^2$. Put
$c_k=\pi(\theta_0)(2\pi)^{d/2}|\mathcal{I}|^{-1/2}\exp(U_k^{\top}\mathcal{I}U_k/2)$, which is bounded away from zero.
Integrating over $s$,
\[
\frac{\mathcal{D}_k}{c_k}=\int e^{r\kappa W_k-r^2\kappa^2/2}\,d\nu(r)+o_P(1),\qquad
\frac{\mathcal{N}_k}{c_k}=\int(U_k-\beta r)\,e^{r\kappa W_k-r^2\kappa^2/2}\,d\nu(r)+o_P(1).
\]
The first integral is at least $1-\lambda$, and $e^{r\kappa w-r^2\kappa^2/2}=\varphi(w-\kappa r)/\varphi(w)$, so the
ratio is $U_k-\beta\,\E_\lambda(r\mid W=W_k)+o_P(1)=U_k-\beta\,a_\lambda(W_k)+o_P(1)$. The risks of the limit distribution are
those of Theorem~\ref{app:thm:limit}(c), and their sum with weights $1-\lambda$ and $\lambda$ is
$\mathrm{tr}(M\mathcal{I}^{-1})+\|\beta\|_M^2\,b_\lambda$.

(c) Write
\[
\sqrt{k}\,\{\mu(\theta_0+s/\sqrt{k})-\mu(\theta_0)\}=\dot\mu^{\top}s+\|s\|\,\omega_k(s),
\]
where $|\omega_k|\le c+\|\dot\mu\|$ and $\sup_{\|s\|\le N_k}|\omega_k(s)|\to0$ whenever $N_k/\sqrt{k}\to0$. Write
$\tilde\pi_k$ for the posterior density of $s$. Steps~1 to~3, applied with $\|s\|$ in place of $s$, show that
$\int\|s\|\,\tilde\pi_k(s)\,ds=O_P(1)$ and that $\int_{\|s\|>N_k}\|s\|\,\tilde\pi_k(s)\,ds\to0$ in probability for every $N_k\to\infty$,
under $P_0$ and by contiguity under every $P^{(k)}_{t,r}$. Hence
\[
\sqrt{k}\,\{\hat\mu_k-\mu(\theta_0)\}=\dot\mu^{\top}\sqrt{k}\,(\hat\theta_k-\theta_0)+o_P(1),
\]
and (b) applies.
\end{proof}

Three remarks on what the theorem says. The lower bound in (a) is for estimators that are regular in the direction of
the model parameter and otherwise arbitrary. They may depend on $r$ in any way, which distinguishes them from the
asymptotically linear estimators of Theorem~\ref{app:thm:exchange}. Part (b) is a statement about limit distributions.
For the truncated loss $\min(\|x\|_M^2,c)$ it implies that the risks of the posterior mean converge to those of the
limit distribution, which increase to the risks of Theorem~\ref{app:thm:limit}(c) as $c\to\infty$. For the loss without
truncation this needs uniform integrability of $k\|\hat\theta_k-\theta_0\|^2$ in addition. Table~\ref{app:tab:local}
supports it, and we do not prove it. Finally, the same expansion holds for the one step
estimator $\hat\theta_{\mathrm{eff}}-\hat\beta\,a_\lambda(\hat W_k)/\sqrt{k}$ whenever $\hat\theta_{\mathrm{eff}}$ is
efficient, $\hat\beta\to\beta$ and $\hat W_k-W_k\to0$ in probability, since $a_\lambda$ is Lipschitz. If $\kappa=0$
the argument of Step~3 gives the constant correction $\beta\lambda\int r\,dG$: the posterior on $r$ does not move,
and the posterior mean can only subtract the prior mean of the bias.

Independent errors in single cells are covered. If each of the $c$ cells of a row is replaced independently with
probability $r/\sqrt{k}$, the distribution of a row is $P_\theta+(r/\sqrt{k})\sum_j(H^{(j)}_\theta-P_\theta)$ up to terms of
order $1/k$, where $H^{(j)}_\theta$ is the distribution of a row with cell $j$ in error. To first order this is the model
above with rate $cr/\sqrt{k}$ and $H_\theta$ the average of the $H^{(j)}_\theta$. The proof of
Theorem~\ref{app:thm:attain}(b) uses the form of the contamination only through Assumption~L and the bound on the
second moment of the density ratio. Both hold here when the rows with several cells in error also have square
integrable density ratios.

\begin{table}[ht]
\centering\small
\caption{Check of Theorem~\ref{app:thm:attain}(b) in the model of Example~\ref{app:ex:local}: root mean square of the
remainder $\sqrt{k}(\hat\theta_k-\theta_0)-\{U_k-\beta\,a_\lambda(W_k)\}$ for the exact posterior mean, on clean /
contaminated tasks; $r_0=1.6$, $\lambda=0.4$, prior $N(0,100)$ on $\theta$, 2000, 2000, 1000 and 500 replications.
The last column is the root mean square of the correction $\beta\,a_\lambda(W_k)$ itself.}\label{app:tab:remainder}
\vskip 0.1in
\begin{tabular}{lccccc}
\toprule
 & $k=256$ & $k=1024$ & $k=4096$ & $k=16384$ & Correction\\
\midrule
$\delta=0.5$, signal $0.30$ & 0.011 / 0.013 & 0.005 / 0.006 & 0.003 / 0.003 & 0.001 / 0.001 & 0.32 / 0.33\\
$\delta=1$, signal $1.36$ & 0.140 / 0.176 & 0.088 / 0.109 & 0.055 / 0.069 & 0.031 / 0.038 & 0.55 / 1.04\\
$\delta=1.5$, signal $4.0$ & 0.477 / 0.627 & 0.383 / 0.496 & 0.294 / 0.334 & 0.222 / 0.238 & 0.38 / 2.1\\
\quad median absolute value & 0.110 / 0.229 & 0.047 / 0.126 & 0.016 / 0.066 & 0.006 / 0.031 & \\
\bottomrule
\end{tabular}
\end{table}

The remainder vanishes at about the rate $k^{-1/2}$ for the shift of half a standard deviation. It vanishes more
slowly for the larger shifts, where $h$ has heavy tails and the normal approximation to $W_k$ is slow. For
$\delta=1.5$ the median of its absolute value falls from $0.11$ to $0.006$ on clean tasks, while the root mean square
is still dominated by a few contexts with extreme values of $h$.

\fi

\section{Experimental Details}\label{app:details}

\para{Synthetic tables.} Half of the clean training tables come from our generator. A task is a structural causal
model on a random directed acyclic graph over the covariates, the outcome and up to four hidden variables. Each node
is a random function of its parents: linear, a small neural network, a product of two parents, a sum of regression
trees, or a sinusoid of a random projection. Noise is normal, uniform, Student, lognormal or a mixture of two
components, with a scale drawn uniformly on a logarithmic scale. In part of the tasks the scale depends on the
parents. Variables are then given random marginal types, and some are rounded or turned into unordered categories.
The other half come from the generator released with \ticl{} \citep{qu2026}. The number of covariates is
$\lceil16\,u^{1.4}\rceil$ with $u$ uniform on the unit interval. Contexts have 16, 32, 64, 128, 256 or 512 rows with
probabilities $0.06$, $0.12$, $0.20$, $0.22$, $0.22$ and $0.18$, and every table has 64 query rows.

\para{Errors in training.} The three kinds of error are described in Section~\ref{sec:method}. A robust standard
deviation is $1.4826$ times the median absolute deviation of the clean context outcome from its median, and at least
a quarter of its standard deviation. In the runs called main below, row errors affect $2\%$ to $20\%$ of the rows,
with sizes of 3 to 12 robust standard deviations and random signs.

\para{Further training of \tpfn{}.} We use the machinery for further training in the public package of the model,
with our context and query rows in place of its random split. The loss is the model's own, the negative logarithm
of the predicted probability of the bin of the clean query outcome. The outcome is standardized by the context as it is
given, corrupted or not, exactly as at prediction time. Optimization is by AdamW for 1,000 steps of 8 tables,
with two ensemble members for each table. The learning rate rises linearly to $10^{-5}$ over the first $5\%$ of the
steps and then follows a cosine decay; gradients are clipped at norm one, and precision is mixed. The part of the network that
serves classification is not updated. Of about 8,000 tables, \res{train:tpfn:skipped} gave a loss that was not
finite and were skipped. The model has 219 million parameters and the run took \res{train:tpfn:minutes} minutes on
one GPU with 32 GB of memory. The released weights carry a licence for research and evaluation, and the weights
trained here are a derivative under the same terms.

\para{Further training of \ticl{}.} The released regressor has 28.6 million parameters and predicts 999 quantiles.
We minimize the pinball loss of these quantiles at the clean query outcomes. The optimizer is the same, at a peak
learning rate of $2\times10^{-5}$, for 4,000 steps of 32 tables computed in passes of 8 tables. Errors enter
$35\%$ of the contexts. The outcome is centered and scaled by the mean and standard deviation of the context, as the
released package does at prediction. Before any error, $30\%$ of the clean tables have their outcome $y$ replaced by
a monotone function of $z=(y-\bar y)/s_y$, computed over the whole table: with probability one half $\exp(\lambda z)$
with $\lambda$ uniform on $[0.4,1.2]$ and a random sign, and otherwise $\operatorname{sign}(z)\,|z|^{g}$ with $g$
uniform on $[1.5,3]$. These outcomes have long or skewed tails that are part of the clean distribution. The run took
\res{train:ticl:minutes} minutes on the same GPU. Appendix~\ref{app:sec:rules} describes the runs that led to this
recipe, including a first recipe that scaled the outcome by its median and robust standard deviation and had errors
in $70\%$ of the contexts.

\para{Diffusion model.} The network has ten layers of width 256 with eight attention heads and feedforward maps of
width 1024, in total 14.6 million parameters. Every cell of the table is a token. The value of a cell enters through
two features, the standardized value clipped at $\pm10$ and its inverse hyperbolic sine. The noise level of a query row
sets the scale and the shift of the normalization layers. We use the preconditioning of
\citet{karras2022} with data scale one; training noise levels $\sigma$ are lognormal with
$\log\sigma\sim N(-1.2,1.2^2)$, and samples are drawn with the second order sampler of \citet{karras2022} in 32
steps. The two models of the paper were trained from scratch for 60,000 steps at a peak learning rate of
$3\times10^{-4}$, in batches of about 80,000 cells. Their tasks came from our generator, with up to 12 outcomes and
with missing outcome cells in half of the tasks. An exponential moving average of the weights is evaluated. One model saw errors
in $40\%$ of its contexts (the main row errors, errors in single outcome cells, and covariate errors) and the
other saw none. All other settings were equal.

\para{Tables with one outcome.} We use the 13 regression tasks of TabArena, version 0.1, each with its first
official outer split. They are QSAR fish toxicity, concrete compressive strength, healthcare insurance expenses, airfoil self
noise, used Fiat 500, wine quality, QSAR TID 11, Miami housing, houses, superconductivity, food delivery time,
physiochemical protein and diamonds (Table~\ref{app:tab:pertable}). Categorical covariates become integer codes, and
tasks with more than 16 covariates keep the 16 with the largest absolute Spearman correlation with the outcome on
the training part. For contexts of 1,000 and 4,000 rows only the tables with at least that many training rows are
used, which leaves \res{ntab:1000} and \res{ntab:4000} tables.

\para{Error conditions at test time.} Errors are added to the outcomes of the context after the split. Their sizes
are in standard deviations of the clean context outcome. Their signs are independent and random or, where marked one
way, shared by all bad rows. Unit and decimal point errors multiply or divide the outcome by $2.2$ and by
10. In the first covariate condition, $10\%$ of the rows have the covariate most correlated with the outcome
replaced by its mean plus or minus 6 standard deviations. In the second, each covariate cell is replaced in this way
with probability $5\%$, and a binary covariate is flipped. In the influence experiments of
Figure~\ref{fig:released}, contexts have 256 rows, three contexts are drawn for each table and 200 test rows are
scored. A single row has its outcome raised by 1 to 48 standard deviations, or $2\%$ to $40\%$ of the rows are moved
by 16 standard deviations, all upward or with random signs.

\para{Baselines.} All released models are used through their public packages with eight ensemble members. Missing covariates are passed to them as missing. The
residual filter computes residuals out of fold in five folds with the same model and two ensemble members. It drops
the rows whose residual differs from the median residual by more than $c$ times $1.4826$ times the median absolute
deviation of the residuals. It then predicts from the remaining rows with eight ensemble members. If fewer than half of
the rows would remain, all rows are kept. The adaptive cutoff of \citet{gervini2002} uses the same residuals,
centred at their median and divided by $1.4826$ times their median absolute deviation. With $F_n$ the empirical
distribution function of their absolute values and $F_0(t)=2\Phi(t)-1$, it computes
$d_n=\sup_{t\ge2.5}\max\{F_0(t)-F_n(t),0\}$ and drops the $\lfloor nd_n\rfloor$ rows with the largest absolute
residuals. On clean normal residuals $d_n\to0$, so no row is dropped in the limit.

\para{Scores and tests.} Every method is scored on $m=80$ draws from its predictive distribution for each test row.
For \tpfn{} they are sampled from its predicted bar distribution, and for \ticl{} by inverting its predicted
quantile function, interpolated between 105 levels from 0.001 to 0.999. The continuous ranked probability
score and the energy score are estimated from the draws as the mean distance of the draws to the observed outcome
minus half the mean distance over the $m(m-1)$ ordered pairs of distinct draws, which is unbiased for the score of
the predictive distribution. The interval of nominal level $90\%$ runs from the $5\%$
to the $95\%$ quantile of the draws. A ratio is the geometric mean over tables of the ratio of scores averaged over contexts and test rows. The Wilcoxon signed rank test is two sided and is applied to the
logarithms of the ratios of the tables. No correction for multiple comparisons is applied.

\para{Tables with several outcomes.} Table~\ref{app:tab:multidata} lists the nine tables, from the collection of
\citet{spyromitros2016}. Rows with missing values are dropped. Covariates are ranked by their largest absolute
Spearman correlation with any outcome, computed in each draw on the rows outside its test set before errors are
added, and the first 16 are kept. Of more than 12 outcomes, the first 12 in the order of the file are kept. The context is a random sample of
$\min\{256,\mathrm{round}(0.7n)\}$ rows, drawn five times. Up to 256 of the remaining rows are scored on
outcomes standardized by the mean and standard deviation of the clean context. A chain takes the outcomes in the
order of the file and draws by ancestral sampling. Row errors move all outcomes of $10\%$ of the rows by 8 standard
deviations with independent signs, and cell errors move each outcome cell with probability $10\%$. The cell filter
works along the chain. At step $j$ it fits the model in five folds to predict outcome $j$ from the covariates and
the cleaned earlier outcomes, and it flags the cells whose residual out of fold exceeds the cutoff. The flagged rows
are left out of the fit of step $j$. When outcome $j$ is a predictor in later steps, its flagged values are replaced
by their predictions out of fold. The chain of trained \ticl{} models in Table~\ref{tab:multi} uses the weights of the run
called main in Appendix~\ref{app:sec:rules}.

\begin{table}[ht]
\caption{Tables with several outcomes: rows $n$, covariates $p$ before the ranking (16 are kept in each draw),
outcomes $q$ after reduction, and context rows.}
\label{app:tab:multidata}
\vskip 0.1in
\centering\small
\begin{tabular}{lrrrr}
\toprule
Table & $n$ & $p$ & $q$ & Context\\
\midrule
andro & 49 & 30 & 6 & 34\\
atp1d & 337 & 370 & 6 & 236\\
atp7d & 296 & 370 & 6 & 207\\
rf1 & 9{,}005 & 64 & 8 & 256\\
rf2 & 7{,}679 & 576 & 8 & 256\\
scm1d & 9{,}803 & 280 & 12 & 256\\
scm20d & 8{,}966 & 61 & 12 & 256\\
scpf & 143 & 22 & 3 & 100\\
wq & 1{,}060 & 16 & 12 & 256\\
 
\bottomrule
\end{tabular}
\end{table}

\para{Confirmation tables.} Table~\ref{app:tab:hodata} lists the \res{ho:ntab} tables of \ctr{} that were kept. Ten
were left out because they share their source data with a TabArena table: airfoil self noise, concrete compressive
strength, physiochemical protein, superconductivity, red wine, white wine, California housing, diamonds, Miami
housing and QSAR fish toxicity. The table health insurance was kept; its outcome is hours worked, not medical
expenses. Preprocessing and scoring are those of the development tables. The official splits did not download, and
a test part of one third of the rows, drawn with the task number as seed, replaces them.

\para{Last tables.} Table~\ref{app:tab:grindata} lists the \res{gr:ntab} tables of the regression suites of
\citet{grinsztajn2022} (OpenML 335 and 336) that were kept. Left out were the tables that share their source with a
TabArena or CTR23 table (California housing, Brazilian houses, King County house sales, diamonds, abalone, wine
quality, Miami housing, superconductivity, computer activity), those with more than 100,000 rows, and the second
copy of a table that appears in both suites. Preprocessing, split and scoring are those of the confirmation tables.

\begin{table}[ht]
\caption{Last tables: rows in the training part, test rows scored, and covariates after reduction.}
\label{app:tab:grindata}
\vskip 0.1in
\centering\small
\begin{tabular}{lrrr}
\toprule
Table & Training rows & Test rows & Covariates\\
\midrule
analcatdata\_supreme & 2{,}702 & 500 & 7\\
Mercedes\_Benz\_Greener\_Manufacturing & 2{,}806 & 500 & 16\\
visualizing\_soil & 5{,}761 & 500 & 4\\
topo\_2\_1 & 5{,}924 & 500 & 16\\
yprop\_4\_1 & 5{,}924 & 500 & 16\\
sulfur & 6{,}721 & 500 & 6\\
Ailerons & 9{,}167 & 500 & 16\\
pol & 10{,}000 & 500 & 16\\
elevators & 11{,}066 & 500 & 16\\
Bike\_Sharing\_Demand & 11{,}586 & 500 & 11\\
house\_16H & 15{,}190 & 500 & 16\\
seattlecrime6 & 34{,}688 & 500 & 4\\
 
\bottomrule
\end{tabular}
\end{table}

\begin{table}[ht]
\caption{Confirmation tables: rows in the training part, test rows scored, and covariates after reduction.}
\label{app:tab:hodata}
\vskip 0.1in
\centering\small
\begin{tabular}{lrrr}
\toprule
Table & Training rows & Test rows & Covariates\\
\midrule
forest\_fires & 345 & 172 & 12\\
student\_performance\_por & 433 & 216 & 16\\
energy\_efficiency & 512 & 256 & 8\\
cars & 536 & 268 & 16\\
geographical\_origin\_of\_music & 706 & 353 & 16\\
solar\_flare & 711 & 355 & 9\\
socmob & 771 & 385 & 5\\
Moneyball & 822 & 410 & 14\\
auction\_verification & 1{,}362 & 500 & 7\\
space\_ga & 2{,}072 & 500 & 6\\
abalone & 2{,}785 & 500 & 8\\
cpu\_activity & 5{,}462 & 500 & 16\\
kin8nm & 5{,}462 & 500 & 8\\
pumadyn32nh & 5{,}462 & 500 & 16\\
grid\_stability & 6{,}667 & 500 & 12\\
brazilian\_houses & 7{,}128 & 500 & 9\\
naval\_propulsion\_plant & 7{,}956 & 500 & 14\\
fifa & 12{,}786 & 500 & 16\\
kings\_county & 14{,}409 & 500 & 16\\
health\_insurance & 14{,}848 & 500 & 11\\
fps\_benchmark & 16{,}416 & 500 & 16\\
cps88wages & 18{,}770 & 500 & 6\\
sarcos & 32{,}622 & 500 & 16\\
video\_transcoding & 45{,}856 & 500 & 16\\
wave\_energy & 48{,}000 & 500 & 16\\
 
\bottomrule
\end{tabular}
\end{table}

\section{Criteria Fixed Before the Results}\label{app:sec:rules}

The experiments were run in stages. For each stage the criteria below were written into the project record before
the results existed, and they are reported here with their outcomes, including the failures. Unless stated
otherwise, a criterion refers to geometric means over the 13 tables at 256 context rows.

\para{A probe.} The released \ticl{} was trained further for 1,000 steps with errors in $40\%$ of the contexts.
Criteria: a cost on clean tables of at most $2\%$ at 64 and at 256 rows, and a gain of at least $5\%$ at 256 rows in
at least two of three error conditions. Both held. The ratios to the released model were
\res{r:64:probe/rel:clean} and \res{r:256:probe/rel:clean} on clean tables, and \res{r:256:probe/rel:rows_10},
\res{r:256:probe/rel:shift10_3} and \res{r:256:probe/rel:shiftup10_3} under $10\%$ gross errors and under errors of
3 standard deviations with random signs and in one direction.

\para{Influence and breakdown.} Three statements were fixed for two pairs, each to hold on at least 9 of 13
tables: the probe weights against the released \ticl{}, and the diffusion model trained with errors against the one
trained without. First, that a model trained without errors follows a single gross error and a model trained with errors
rejects it. Rejecting means that the shift caused by an error of 48 standard deviations is at most half of
the largest shift over all sizes. This was not as expected: the released \ticl{} and the diffusion model trained
without errors already reject a single gross error, on \res{reject:TabICLv2} and \res{reject:scm_clean} tables.
Second, that training with errors raises the share of rows, all raised by 16 standard deviations, at which the bias
of the prediction exceeds half a standard deviation. This failed for both pairs: the share was higher on
\res{brk:TabICLv2_ft>TabICLv2} and \res{brk:scm_nx>scm_clean} of 13 tables. Third, that with random signs and $20\%$
bad rows the score of the model trained with errors is at most $0.9$ of that of its counterpart. This held for both
pairs, with ratios of \res{pm:TabICLv2_ft/TabICLv2:20} and \res{pm:scm_nx/scm_clean:20} and on every table.

\para{Control and breakdown.} Three runs of 2,000 steps saw the same clean tables in the same order. The
run called main had errors in $40\%$ of the contexts, and a control had none. A third, called wide, was as main but
with row errors in up to $40\%$ of the rows, of up to 20 robust standard deviations, all in one direction in half
of the tables. Three criteria
were fixed. The gain comes from the errors if the control gains at most half as much as main in each of three error
conditions. Main is good enough if it loses at most $4\%$ under $10\%$ gross errors against its own score on clean
tables and costs at most $1\%$ on clean tables. The breakdown point moves if the share of the previous paragraph is higher for wide
than for main on at least 9 of 13 tables, at a cost on clean tables of at most $1\%$ against main. The first held:
the control stood at \res{r:256:ctrl/rel:rows_10}, \res{r:256:ctrl/rel:shift10_3} and
\res{r:256:ctrl/rel:shiftup10_3} of the released model against \res{r:256:main/rel:rows_10},
\res{r:256:main/rel:shift10_3} and \res{r:256:main/rel:shiftup10_3} for main. The second failed: main lost
\res{loss1:256:TICL_main:rows_10}\% and cost \res{r:256:main/rel:clean:cost}\% on clean tables. The third held: the
share was higher for wide on \res{brk:TICL_brk>TICL_main} of 13 tables, and at $40\%$ bad rows with random signs the
score of wide was \res{pm:TICL_brk/TICL_main:40} of that of main.

\para{The recipe.} Three runs of 4,000 steps with errors in $70\%$ of the contexts followed: wide as before; the
same at a learning rate of $5\times10^{-5}$; and the same with the robust scaling of the outcome. Criterion: a run
passes if it loses at most $4\%$ under $10\%$ gross errors against its own score on clean tables and costs at most
$1\%$ on clean tables. Among the runs that pass, the one with the smallest loss is chosen. No run passed. The
three lost \res{loss1:256:TICL_fa:rows_10}\%, \res{loss1:256:TICL_fb:rows_10}\% and
\res{loss1:256:TICL_fc0:rows_10}\% and cost \res{r:256:fa/rel:clean:cost}\%, \res{r:256:fb/rel:clean:cost}\% and
\res{r:256:fc0/rel:clean:cost}\%. We adopted the third as the first recipe, knowing that it misses the criterion on
clean tables. The robust scaling without any training makes the released model
\res{r:256:rs/rel:clean:cost}\% worse on clean tables: the model has to be trained with the scaling it will see.

\para{\tpfn{} and filters.} The recipe was then applied once to \tpfn{}, without the robust scaling, which its
package does not offer. Two criteria were fixed. The cost of a filter on clean tables is the price of its
robustness if every cutoff that costs at most $2\%$ on clean tables loses at least $10\%$ under gross errors. The
trained model succeeds if it costs at most $1\%$ on clean tables and is no worse than the filter at $3.5$ under $10\%$ and under
$20\%$ gross errors. No cutoff cost $2\%$ or less (the costs were \res{r:256:trim/rel:clean:cost}\%,
\res{r:256:trim5/rel:clean:cost}\% and \res{r:256:trim8/rel:clean:cost}\%), so the first criterion was not put to a
test. The second failed narrowly: the cost on clean tables was \res{r:256:ft/rel:clean:cost}\%, and the ratios to
the filter at $3.5$ were \res{r:256:ft/trim:rows_10} and \res{r:256:ft/trim:rows_20}.

\para{Which filter.} Criteria for Section~\ref{sec:which}: the difficulty is real if each of the four fixed
choices has a worst case of at least $5\%$ against the oracle over the fifteen settings. Training answers it if the trained \tpfn{} has a smaller
worst case than each of them. Both held, the second narrowly: the worst cases were
\res{reg:256:TabPFN35_trim:worstpct1}\%, \res{reg:256:TabPFN35_trim5:worstpct1}\% and
\res{reg:256:TabPFN35_trim8:worstpct1}\% for the three filters and \res{reg:256:TabPFN35_ft:worstpct1}\% for the
trained model. At 64 rows, which was reported but was not part of the criterion, the filter at $3.5$ has a smaller worst
case than the trained model, \res{reg:64:TabPFN35_trim:worstpct1}\% against
\res{reg:64:TabPFN35_ft:worstpct1}\%.

\para{Other kinds of error.} Criterion: the trained \tpfn{} is at most $1.00$ of the released one under unit and
decimal point errors and at most $1.01$ under the two covariate conditions. It held for the first two
(\res{r:256:ft/rel:unit5} and \res{r:256:ft/rel:dec3}) and failed for the covariate conditions
(\res{r:256:ft/rel:xerr_10} and \res{r:256:ft/rel:xcells5_6}).

\para{Large contexts.} Criterion, at 1,000 and at 4,000 rows: the trained \tpfn{} is at most $0.90$ of the released
one under $10\%$ and under $20\%$ gross errors and at most $1.02$ on clean tables. It held at both sizes
(Section~\ref{sec:large}).

\para{Confirmation tables.} After the paper was drafted, the trained models were evaluated once on the
\res{ho:ntab} tables of Section~\ref{sec:setup}, with no further training. The criteria were written into the
project record before the tables were downloaded, together with the rule that leaves out the tables of \ctr{} that
share their source data with a TabArena table. Table~\ref{app:tab:heldout} gives them with their outcomes. The
criterion on \ticl{}, fixed for its first recipe, failed on clean tables; Section~\ref{sec:main} describes where the
cost arose.
\ifcsname res@ho:read:3a\endcsname\else Reading 3 needs the sweep over error sizes, which was still running when this
version was compiled.\fi

\begin{table}[ht]
\caption{Criteria fixed before the confirmation tables were downloaded, and their outcomes. Ratios are geometric
means over the \res{ho:ntab} tables at 256 context rows unless stated; the oracle of reading 3 is the best of no
filter and the three filters on each table.}
\label{app:tab:heldout}
\vskip 0.1in
\centering\small
\begin{tabular}{lp{5.4cm}p{3.4cm}p{3.6cm}l}
\toprule
 & Comparison & Criterion & Result & Outcome\\
\midrule
1 & \tpfn{} trained against released, $10\%$ and $20\%$ gross errors & $\le0.90$, better on $80\%$ of tables & 0.722 and 0.460; 25 and 25 of 25 & held\\
2 & The same, clean tables & $\le1.03$ & 1.014 & held\\
3a & Worst case of each fixed choice against the oracle & $\ge1.05$ for all four & 4.072, 1.096, 1.102, 1.231 & held\\
3b & Worst case of the trained \tpfn{} & best fixed choice $+\,0.01$ & 1.078 against 1.096 & held\\
4 & Readings 1 and 2 at 64 rows & as 1 and 2 & 0.741 and 0.488; 25 and 25 of 25; 1.007 & held\\
5 & \ticl{} trained with the first recipe against released: gross errors; clean & $\le0.90$; $\le1.03$ & 0.702 and 0.460; 1.067 & failed\\
6 & Trained \tpfn{} against the filter at 5, $20\%$ gross errors & $\le1.05$ & 0.961 & held\\
 
\bottomrule
\end{tabular}
\end{table}

\para{Revision of the recipe for \ticl{}.} After the first recipe failed on the confirmation tables, three runs
changed one setting each (stage 1), and three more started from the best of them (stage 2). Criteria, fixed before
each stage and computed over the \res{tf:ntab} development and confirmation tables against the released model: cost
on clean tables at most $2\%$ at 256 rows, no table above $15\%$, cost at most $2\%$ at 4,000 rows (over the
\res{tf:ntab4000} tables with at least 4,000 training rows), and at most $0.90$ and $0.80$ under $10\%$ and $20\%$
gross errors. No run passed (Table~\ref{app:tab:ticlfix}). By the rule fixed in advance, the run with the smallest
cost on clean tables at 256 rows among those that meet the last criterion, S2a, was tested once on the
\res{gr:ntab} tables of \citet{grinsztajn2022}, with the criteria of Table~\ref{app:tab:grin}, written before they
were downloaded. S2a is the trained \ticl{} of the paper.

\begin{table}[ht]
\caption{Runs for \ticl{}, as ratios of geometric means to the released model over the \res{tf:ntab} development and
confirmation tables: clean tables at 256 rows, the worst single table there, clean tables at 4,000 rows, and $10\%$
and $20\%$ gross errors at 256 rows. $\rho$ is the share of contexts with errors.}
\label{app:tab:ticlfix}
\vskip 0.1in
\centering\small
\begin{tabular}{lrrrrrl}
\toprule
Run & Clean & Worst & Clean, 4,000 & $10\%$ & $20\%$ & Passes\\
\midrule
First recipe (robust scaling, $\rho=0.7$) & 1.051 & 1.514 & 1.129 & 0.724 & 0.481 & no\\
\addlinespace
R1: SD scaling, $\rho=0.7$ & 1.025 & 1.243 & 1.049 & 0.727 & 0.494 & no\\
R2: SD scaling, $\rho=0.35$ & 1.021 & 1.260 & 1.045 & 0.738 & 0.509 & no\\
R3: robust scaling, $\rho=0.35$ & 1.053 & 1.478 & 1.117 & 0.731 & 0.492 & no\\
S2a: R2 and heavy tails (chosen) & 1.020 & 1.246 & 1.042 & 0.741 & 0.509 & no\\
S2b: R2 and contexts to 2,048 rows & 1.022 & 1.283 & 1.040 & 0.740 & 0.508 & no\\
S2c: R2 and both & 1.023 & 1.263 & 1.038 & 0.741 & 0.509 & no\\
 
\bottomrule
\end{tabular}
\end{table}

\begin{table}[ht]
\caption{Criteria fixed before the \res{gr:ntab} last tables were downloaded, and their outcomes, at 256 context rows.
Ratios are geometric means over the tables.}
\label{app:tab:grin}
\vskip 0.1in
\centering\small
\begin{tabular}{p{6.2cm}p{3.4cm}p{3.6cm}l}
\toprule
Comparison & Criterion & Result & Outcome\\
\midrule
\ticl{}, revised recipe, against released: clean; $10\%$ and $20\%$ gross errors & $\le1.03$; $\le0.90$; $\le0.80$ & 1.003; 0.657 and 0.452 & held\\
\tpfn{} trained against released, $10\%$ and $20\%$ gross errors & $\le0.90$, better on $80\%$ of tables & 0.633 and 0.398; 12 and 12 of 12 & held\\
The same, clean tables & $\le1.03$ & 1.018 & held\\
 
\bottomrule
\end{tabular}
\end{table}

\para{Runs added after a review.} Four runs answered points raised by a reviewer, with readings fixed before each
run (results/review\_plan.md). First, the covariates of the tables with several outcomes had been ranked on all
rows, test rows included; they are now ranked in each draw without its test rows, and Table~\ref{tab:multi} was
replaced whatever it showed (its largest change is 1.6 points). Second, a twin of the trained \tpfn{} without the
error layer: the share of the gain due to the errors in the prior had to be at least 0.75 on both sets under $10\%$
and $20\%$ gross errors at 256 rows. It is \res{r:256:ctrl35:share:rows_10} and \res{r:256:ctrl35:share:rows_20} on the
development tables and \res{ho:256:ctrl35:share:rows_10} and \res{ho:256:ctrl35:share:rows_20} on the confirmation
tables, so the criterion held. Third, the adaptive cutoff: the trained model keeps its lead if its worst case on the
confirmation tables at 256 rows is below that of the adaptive cutoff. It is \res{ho:reg:256:TabPFN35_ft:worst} against
\res{ho:reg:256:TabPFN35_gy:worst}, so the criterion held. Fourth, Table~\ref{app:tab:conv}: convergence to $G$ counted
as supported for a released model if at 4,000 rows the first ratio is at most 0.10 and the second at least 0.60, with
the first falling with the context. This holds for \tpfn{} at both shares and not for \ticl{}, whose first ratio is
\res{conv:TabICLv2:10:4000:G} and \res{conv:TabICLv2:20:4000:G}; the introduction says so.

\para{After the results.} The comparison with the contaminated distribution in Section~\ref{sec:released} and
Table~\ref{app:tab:recorded} was made when all experiments were complete, and so was the reading of the influence
experiments in its light. The limit of Proposition~\ref{prop:recorded} has no parameter that could have been
adjusted to the results.

\section{Further Results}\label{app:sec:results}

\begin{table}[ht]
\caption{Worst error relative to the best of the four fixed choices made with knowledge of the errors, over fifteen
settings at 64 and 256 rows and five settings at 1,000 and 4,000 rows. Adaptive cutoff: the rule of
\citet{gervini2002}.}
\label{tab:regret}
\vskip 0.1in
\centering\small
\begin{tabular}{lcccc}
\toprule
Context rows & 64 & 256 & 1,000 & 4,000\\
\midrule
No filter & 3.31 & 3.40 & 3.64 & 4.02\\
Filter at 3.5 & 1.09 & 1.06 & 1.06 & 1.07\\
Filter at 5 & 1.17 & 1.05 & 1.04 & 1.05\\
Filter at 8 & 1.82 & 1.20 & 1.09 & 1.04\\
Adaptive cutoff & 1.11 & 1.08 & 1.08 & 1.10\\
Trained with errors & 1.10 & 1.05 & 1.06 & 1.03\\
 
\bottomrule
\end{tabular}
\end{table}

\begin{table*}[ht]
\caption{Error index with 1,000 context rows (\res{ntab:1000} tables) and 4,000 context rows (\res{ntab:4000}
tables); released \ticl{} on clean contexts of the same size $=100$. Columns: clean; $10\%$ and $20\%$ of outcomes
off by 8 standard deviations; $20\%$ off by 3; $20\%$ off by 20.}
\label{tab:big}
\vskip 0.1in
\centering\small
\begin{tabular}{lcccccccccc}
\toprule
 & \multicolumn{5}{c}{1,000 context rows} & \multicolumn{5}{c}{4,000 context rows}\\
\cmidrule(lr){2-6}\cmidrule(lr){7-11}
 & Clean & $10\%$ & $20\%$ & at 3 & at 20 & Clean & $10\%$ & $20\%$ & at 3 & at 20\\
\midrule
TabICLv2 & 100.0 & 131.8 & 213.7 & 146.3 & 372.6 & 100.0 & 128.5 & 209.9 & 145.7 & 381.7\\
\quad trained with errors & 101.8 & 110.3 & 120.7 & 117.4 & 125.1 & 101.9 & 109.8 & 120.7 & 115.5 & 126.8\\
\addlinespace
TabPFN-3.5 & 95.8 & 125.7 & 194.7 & 139.5 & 360.1 & 94.9 & 123.6 & 193.1 & 137.3 & 392.0\\
\quad filter at 3.5 & 101.5 & 100.0 & 100.7 & 104.3 & 99.9 & 101.8 & 99.5 & 99.7 & 102.7 & 98.8\\
\quad filter at 5 & 99.2 & 99.7 & 100.2 & 105.9 & 99.6 & 99.2 & 97.8 & 98.9 & 102.0 & 98.6\\
\quad trained with errors & 96.6 & 99.9 & 103.3 & 103.8 & 105.3 & 95.4 & 96.9 & 98.7 & 99.9 & 100.7\\
 
\bottomrule
\end{tabular}
\end{table*}

\begin{table}[ht]
\caption{Ratios of scores by context size on the \res{ncommon} tables with at least 4,000 rows.}
\label{app:tab:size}
\vskip 0.1in
\centering\small
\begin{tabular}{lcccc}
\toprule
Context rows & 64 & 256 & 1,000 & 4,000\\
\midrule
TabPFN-3.5 trained against released, clean & 1.013 & 1.041 & 1.011 & 1.006\\
\quad 20\% bad rows & 0.585 & 0.573 & 0.550 & 0.511\\
Filter at 5 against released, clean & 1.049 & 1.061 & 1.045 & 1.046\\
TabPFN-3.5 trained against filter at 5, clean & 0.966 & 0.982 & 0.968 & 0.962\\
\quad 20\% bad rows & 0.941 & 1.035 & 1.032 & 0.997\\
TabICLv2 trained against released, clean & 0.978 & 1.012 & 1.013 & 1.019\\
\quad 20\% bad rows & 0.414 & 0.572 & 0.581 & 0.575\\
 
\bottomrule
\end{tabular}
\end{table}

\begin{table}[ht]
\caption{Energy score index on nine tables with 3 to 12 outcomes, at most 256 context rows (chained released \ticl{}
on clean contexts $=100$). Gross errors of 8 standard deviations in $10\%$ of the rows or of the outcome cells.}
\label{tab:multi}
\vskip 0.1in
\centering\small
\begin{tabular}{lccc}
\toprule
 & Clean & $10\%$ rows & $10\%$ cells\\
\midrule
Chained TabICLv2 & 100.0 & 135.3 & 211.6\\
\quad trained without errors & 100.0 & 127.4 & 207.2\\
\quad trained with errors & 99.7 & 107.0 & 109.5\\
\addlinespace
Chained TabPFN-3.5 & 97.3 & 119.2 & 193.3\\
\quad cell filter at 3.5 & 109.3 & 109.8 & 108.3\\
\quad cell filter at 5 & 105.6 & 106.3 & 105.5\\
\quad cell filter at 8 & 102.5 & 112.4 & 105.3\\
\quad trained with errors & 97.8 & 104.2 & 104.5\\
 
\bottomrule
\end{tabular}
\end{table}

\begin{table}[ht]
\caption{Error index under errors of other kinds (released \ticl{} on clean contexts $=100$): $5\%$ of outcomes in
the wrong unit, $3\%$ with a misplaced decimal point, $10\%$ of rows with a gross error in the main covariate, and
$5\%$ of covariate cells in error.}
\label{app:tab:kinds}
\vskip 0.1in
\centering\small
\begin{tabular}{lcccccccc}
\toprule
 & \multicolumn{4}{c}{256 context rows} & \multicolumn{4}{c}{64 context rows}\\
\cmidrule(lr){2-5}\cmidrule(lr){6-9}
 & Unit & Decimal & Covariate & Cells & Unit & Decimal & Covariate & Cells\\
\midrule
TabICLv2 & 108.7 & 126.2 & 101.5 & 109.4 & 124.0 & 185.5 & 103.7 & 111.1\\
\quad trained with errors & 104.8 & 111.0 & 102.7 & 109.2 & 104.9 & 122.9 & 101.0 & 106.8\\
TabPFN-3.5 & 101.6 & 104.9 & 98.0 & 103.5 & 105.6 & 109.5 & 100.5 & 106.5\\
\quad filter at 3.5 & 102.2 & 102.2 & 105.6 & 110.5 & 105.8 & 107.9 & 107.1 & 110.3\\
\quad filter at 5 & 101.5 & 100.5 & 101.6 & 106.0 & 106.0 & 104.2 & 105.8 & 109.2\\
\quad trained with errors & 100.6 & 100.8 & 100.4 & 106.3 & 102.2 & 102.3 & 101.7 & 108.5\\
 
\bottomrule
\end{tabular}
\end{table}

\begin{table}[ht]
\caption{Coverage of intervals of nominal level $90\%$ on the 13 tables; gross errors of 8 standard deviations.}
\label{app:tab:cov}
\vskip 0.1in
\centering\small
\begin{tabular}{lcccccc}
\toprule
 & \multicolumn{3}{c}{256 context rows} & \multicolumn{3}{c}{64 context rows}\\
\cmidrule(lr){2-4}\cmidrule(lr){5-7}
 & Clean & $10\%$ & $20\%$ & Clean & $10\%$ & $20\%$\\
\midrule
TabICLv2 & 0.874 & 0.973 & 0.996 & 0.831 & 0.938 & 0.967\\
\quad trained with errors & 0.879 & 0.871 & 0.881 & 0.877 & 0.872 & 0.872\\
TabPFN-3.5 & 0.886 & 0.973 & 0.995 & 0.883 & 0.961 & 0.990\\
\quad filter at 3.5 & 0.865 & 0.881 & 0.883 & 0.855 & 0.876 & 0.881\\
\quad filter at 5 & 0.878 & 0.886 & 0.889 & 0.863 & 0.881 & 0.905\\
\quad filter at 8 & 0.881 & 0.901 & 0.928 & 0.872 & 0.912 & 0.954\\
\quad trained with errors & 0.884 & 0.891 & 0.892 & 0.876 & 0.889 & 0.890\\
 
\bottomrule
\end{tabular}
\end{table}

\begin{table}[ht]
\caption{Mean continuous ranked probability score by table at 256 context rows, on clean contexts and with $20\%$
gross errors. On clean contexts the trained \tpfn{} and both filters pay most on diamonds, the table with the
sharpest clean predictions, where a given price is largest relative to the clean score. Columns in each block: released \ticl{}, trained \ticl{}, released \tpfn{}, \tpfn{} behind the filter
at 5, trained \tpfn{}. Rows $n$ of the training part and covariates $p$ after reduction.}
\label{app:tab:pertable}
\vskip 0.1in
\centering\footnotesize
\setlength{\tabcolsep}{3.5pt}
\begin{tabular}{lrrcccccccccc}
\toprule
 & & & \multicolumn{5}{c}{Clean} & \multicolumn{5}{c}{$20\%$ gross errors}\\
\cmidrule(lr){4-8}\cmidrule(lr){9-13}
Table & $n$ & $p$ & \ticl{} & trained & \tpfn{} & filter & trained & \ticl{} & trained & \tpfn{} & filter & trained\\
\midrule
QSAR\_fish\_toxicity & 604 & 6 & 0.347 & 0.349 & 0.344 & 0.343 & 0.345 & 0.557 & 0.357 & 0.532 & 0.347 & 0.354\\
concrete\_compressive\_strength & 686 & 8 & 0.146 & 0.149 & 0.143 & 0.143 & 0.142 & 0.383 & 0.175 & 0.341 & 0.155 & 0.155\\
healthcare\_insurance\_expenses & 892 & 6 & 0.103 & 0.102 & 0.102 & 0.106 & 0.104 & 0.315 & 0.133 & 0.300 & 0.105 & 0.113\\
airfoil\_self\_noise & 1{,}002 & 5 & 0.139 & 0.143 & 0.134 & 0.138 & 0.134 & 0.484 & 0.203 & 0.343 & 0.153 & 0.156\\
used\_fiat\_500 & 1{,}025 & 7 & 0.198 & 0.200 & 0.192 & 0.193 & 0.192 & 0.416 & 0.205 & 0.374 & 0.195 & 0.201\\
QSAR\_TID\_11 & 3{,}828 & 16 & 0.507 & 0.510 & 0.504 & 0.503 & 0.511 & 0.677 & 0.521 & 0.671 & 0.513 & 0.518\\
wine\_quality & 4{,}331 & 12 & 0.432 & 0.436 & 0.411 & 0.410 & 0.423 & 0.657 & 0.457 & 0.591 & 0.415 & 0.432\\
miami\_housing & 9{,}184 & 15 & 0.143 & 0.143 & 0.140 & 0.150 & 0.140 & 0.399 & 0.172 & 0.359 & 0.152 & 0.151\\
houses & 13{,}760 & 8 & 0.249 & 0.249 & 0.237 & 0.237 & 0.238 & 0.465 & 0.271 & 0.449 & 0.244 & 0.250\\
superconductivity & 14{,}175 & 16 & 0.227 & 0.229 & 0.214 & 0.215 & 0.216 & 0.445 & 0.247 & 0.407 & 0.224 & 0.228\\
Food\_Delivery\_Time & 30{,}300 & 9 & 0.503 & 0.502 & 0.491 & 0.494 & 0.496 & 0.700 & 0.512 & 0.647 & 0.508 & 0.504\\
physiochemical\_protein & 30{,}486 & 9 & 0.394 & 0.406 & 0.386 & 0.385 & 0.390 & 0.587 & 0.422 & 0.568 & 0.400 & 0.407\\
diamonds & 35{,}960 & 9 & 0.079 & 0.082 & 0.071 & 0.099 & 0.088 & 0.286 & 0.112 & 0.244 & 0.079 & 0.093\\
 
\bottomrule
\end{tabular}
\end{table}

Table~\ref{app:tab:size} follows the main comparisons across context sizes on a fixed set of tables.
Table~\ref{tab:multi} gives the results with several outcomes of Section~\ref{sec:multi}, and
Table~\ref{app:tab:kinds} the conditions that the models were not developed on. Table~\ref{app:tab:cov} gives the coverage of intervals and
Table~\ref{app:tab:pertable} the scores by table. At 1,000
and 4,000 rows the intervals of the trained \tpfn{} cover \res{cov:1000:TabPFN35_ft:rows_20} and
\res{cov:4000:TabPFN35_ft:rows_20} of the clean test outcomes under $20\%$ gross errors, against
\res{cov:1000:TabPFN35:rows_20} and \res{cov:4000:TabPFN35:rows_20} for the released model. Those of the
trained \ticl{} cover \res{cov:1000:TICL_fc:rows_20} and \res{cov:4000:TICL_fc:rows_20}, below the nominal level.

\end{document}